\documentclass{article}

\newif\ifanonymised
\ifdefined\AnonMode
  \anonymisedtrue
\else
  \anonymisedfalse
\fi
\newcommand{\anon}[2]{\ifanonymised#1\else#2\fi}

\usepackage[T1]{fontenc}
\usepackage{microtype}
\usepackage{graphicx}
\usepackage{subfigure}
\usepackage{booktabs}
\usepackage{flafter}
\usepackage{placeins}
\usepackage{hyperref}

\ifanonymised
  \usepackage{icml2026}
\else
  \usepackage[accepted]{icml2026}
  \makeatletter
  \renewcommand{\Notice@String}{\textit{Preprint (preliminary version), 2026}.}
  \makeatother
  \hypersetup{
    pdfsubject={arXiv preprint},
    pdfauthor={Jaume Ivars Grimalt},
  }
\fi

\usepackage{amsmath}
\usepackage{amssymb}
\usepackage{mathtools}
\usepackage{amsthm}

\usepackage[capitalize,noabbrev]{cleveref}

\theoremstyle{plain}

\theoremstyle{definition}

\theoremstyle{remark}

\usepackage[textsize=tiny]{todonotes}

\newcommand{\accUntiedSZero}{81.91}
\newcommand{\accUntiedSOne}{81.60}
\newcommand{\accUntied}{81.76}
\newcommand{\accTiedSZero}{80.34}
\newcommand{\accTiedSOne}{80.38}
\newcommand{\accTied}{80.36}
\newcommand{\accAllTied}{78.99}
\newcommand{\accTiedDTwentySeven}{80.26}
\newcommand{\accGapTied}{1.40}
\newcommand{\accGapTiedLow}{1.22}
\newcommand{\accGapTiedHigh}{1.57}
\newcommand{\accGapAllTied}{2.77}
\newcommand{\accRecoveryDTwentySeven}{-0.10}
\newcommand{\accUntiedLegacy}{80.96}
\newcommand{\paramsUntied}{28.59}
\newcommand{\paramsTied}{18.97}
\newcommand{\paramsAllTied}{8.68}
\newcommand{\paramsTiedFracFewer}{34}
\newcommand{\paramsAllFracFewer}{70}

\newcommand{\odeUntied}{80.99}
\newcommand{\odeTied}{80.12}
\newcommand{\odeSwin}{80.32}
\newcommand{\odeRFifty}{79.43}
\newcommand{\odeROneOhOne}{81.05}
\newcommand{\gapUntiedODE}{0.92}
\newcommand{\gapUntiedODESOne}{0.59}
\newcommand{\gapTiedODESOne}{0.39}
\newcommand{\gapTiedODE}{0.22}
\newcommand{\gapSwinODE}{0.76}
\newcommand{\gapRFiftyODE}{0.91}
\newcommand{\gapROneOhOneODE}{0.62}
\newcommand{\accSwin}{81.08}
\newcommand{\accRFifty}{80.34}
\newcommand{\accROneOhOne}{81.67}
\newcommand{\refineLossBound}{one}

\newcommand{\angleUntiedRefine}{24}
\newcommand{\angleTiedRefine}{11}
\newcommand{\relDistUntied}{0.41}
\newcommand{\relDistTied}{0.20}

\newcommand{\bilinearDropLow}{7.7}
\newcommand{\bilinearDropHigh}{23.3}

\newcommand{\strUntied}{0.47}
\newcommand{\strTied}{0.77}
\newcommand{\strTiedNative}{0.70}
\newcommand{\strRandom}{0.33}
\newcommand{\cosUntied}{0.13}
\newcommand{\cosTied}{0.92}
\newcommand{\cosRandom}{0.00}
\newcommand{\intraChordArcUntied}{0.979}
\newcommand{\arcOverChordsPct}{2.1}
\newcommand{\tFiftyUntied}{7.34}
\newcommand{\tFiftyTied}{4.15}
\newcommand{\tFiftyRandom}{4.72}
\newcommand{\alignFirstUntied}{0.20}
\newcommand{\alignLastUntied}{0.68}
\newcommand{\EUntied}{0}
\newcommand{\sMinUntied}{-0.01}
\newcommand{\gramFidelityTol}{0.01}

\newcommand{\turnLow}{77}
\newcommand{\turnHigh}{87}
\newcommand{\turnMean}{82}
\newcommand{\signFlipBoundary}{46.0}
\newcommand{\signFlipInsideUntied}{0.21}
\newcommand{\signFlipInsideTied}{0.12}
\newcommand{\omegaDtTurnLow}{1.3}
\newcommand{\omegaDtTurnHigh}{1.5}

\newcommand{\prefixTiedThree}{72.2}
\newcommand{\prefixUntiedThree}{32.5}
\newcommand{\prefixTiedFive}{78.9}
\newcommand{\prefixUntiedFive}{70.2}
\newcommand{\prefixTiedThreeR}{74.7}
\newcommand{\prefixUntiedThreeR}{29.7}

\newcommand{\eulerTiedThree}{37.5}
\newcommand{\untiedBlocksZeroFourEight}{42.6}
\newcommand{\eqLFour}{69.45}
\newcommand{\eqLSix}{78.33}
\newcommand{\eqLEight}{81.21}

\newcommand{\massiveZeroCost}{12.5}
\newcommand{\randomChannelCost}{0.3}
\newcommand{\secondChannelCost}{0.1}
\newcommand{\massiveMeanCostLow}{1.0}
\newcommand{\massiveMeanCostHigh}{1.5}

\icmltitlerunning{What Extra Euler Steps Reveal About Residual Networks}

\begin{document}

\twocolumn[
\icmltitle{What Extra Euler Steps Reveal About Residual Networks: Feature Dynamics in Weight-Tied and Untied Stages}

\ifanonymised
\begin{icmlauthorlist}
\icmlauthor{Anonymous Authors}{}
\end{icmlauthorlist}
\else
\begin{icmlauthorlist}
\icmlauthor{Jaume Ivars Grimalt}{comp}
\end{icmlauthorlist}
\icmlaffiliation{comp}{Mycrospace, Valencia, Spain}
\icmlcorrespondingauthor{Jaume Ivars Grimalt}{jaume@mycrospace.es}
\fi

\icmlkeywords{Machine Learning, Residual Networks, Neural ODEs, Representation Dynamics, Weight Tying}

\vskip 0.3in
]

\ifanonymised
\printAffiliationsAndNotice{}
\else
\printAffiliationsAndNotice{}
\fi

\begin{abstract}
Residual blocks compute $x + f(x)$, the form of one explicit Euler step, but whether
trained residual networks behave as integrators of an ordinary differential equation
(ODE) is still debated.
We probe trained networks at inference without retraining:
each block is applied $R$ times with step $1/R$, which keeps the integration horizon and
only refines the resolution.
On ConvNeXt, Swin and ResNet, $128$-fold refinement costs
less than one ImageNet top-1 point, whereas changing the horizon drops accuracy to about $1\%$
and interpolating the weights of consecutive blocks costs $8$ to $23$ points.
A trained stage is therefore a sequence of one ODE per block, not a single ODE with
weights that vary smoothly in depth.
The refined path also shows how a stage transports
its features.
In ConvNeXt-T, the nine blocks of stage 3 write nearly orthogonal
directions that no later block undoes, so the path turns sharply at every block
boundary.
When the nine blocks share one set of weights, the same stage becomes a
single smooth flow: with $\paramsTiedFracFewer\%$ fewer parameters it loses $\accGapTied$ top-1
points (two runs per model under one recipe), and the
frozen later layers of the same network already classify its state at $\prefixTiedThree\%$ after
three of the nine blocks, against $\prefixUntiedThree\%$ for the standard model.
We focus on vision; the probe needs no retraining, and transformer language
models, looped ones in particular, are the natural next test.
\anon{Code is provided in the supplementary material.}{Code:
\url{https://github.com/jaume2000/dynamics_skip_nn}.}
\end{abstract}

\section{Introduction}
\label{sec:intro}

\begin{figure*}[t]
    \centering
    \includegraphics[width=\textwidth]{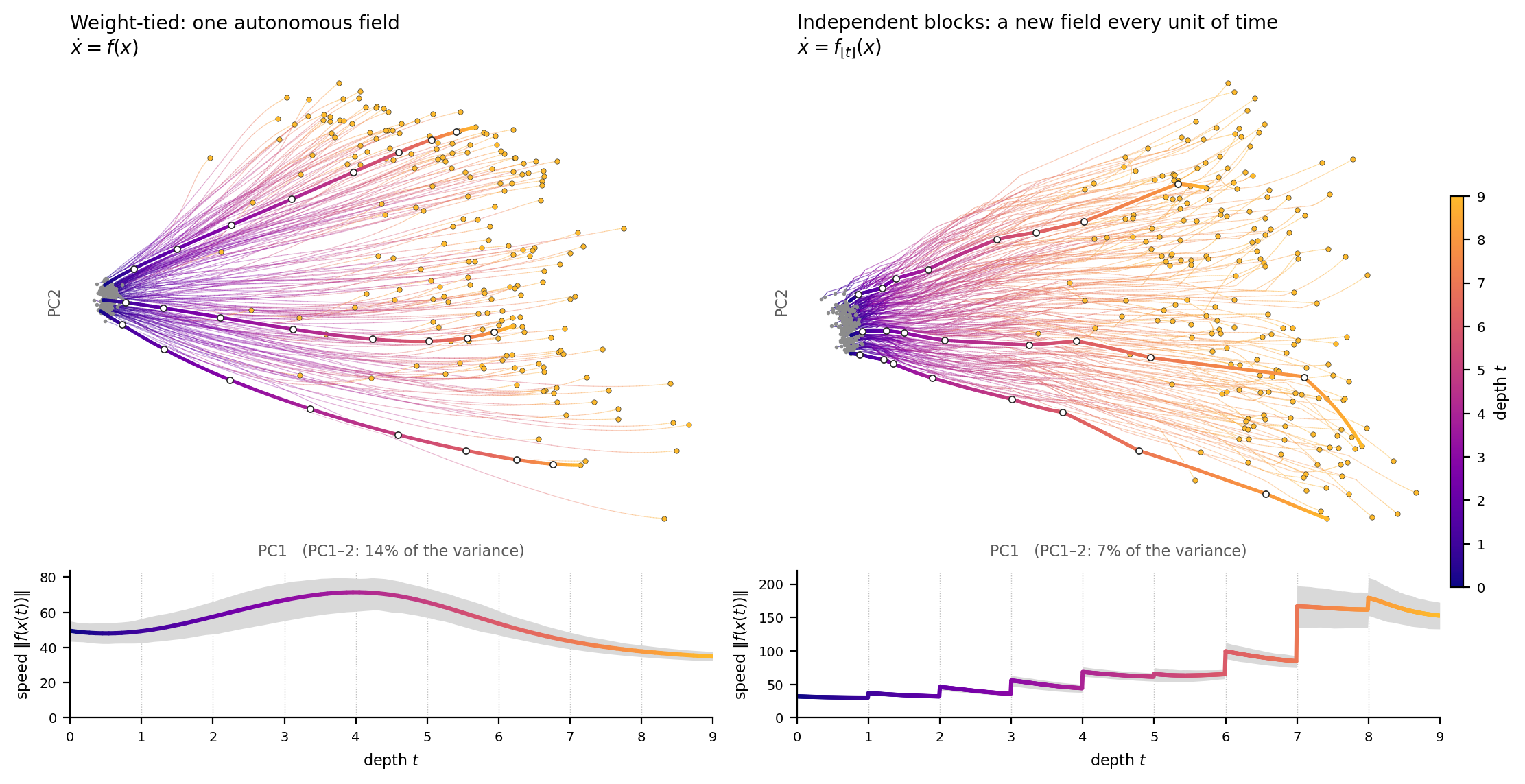}
    \caption{Stage-3 feature trajectories of a weight-tied ConvNeXt (left; $100$
    applications of the shared block with $\Delta t{=}0.09$) and a
    standard ConvNeXt-T (right; each of nine blocks applied $R{=}100$ times with
    $\Delta t{=}0.01$), both integrated with Euler up to horizon $T{=}9$
    (two dominant channels removed; $200$ ImageNet validation images, $20$ from each of
    $10$ classes).
    \textbf{Top:} states are flattened and mapped to $2048$ dimensions with a
    fixed Gaussian random projection
    \citep{johnson1984extensions,dasgupta2003elementary}, and PCA is fitted on all
    projected states of each model \citep{halko2011finding}; paths coloured by
    depth $t$, white dots mark integer $t$.
    \textbf{Bottom:} residual speed $\|f(x(t))\|$ (mean over images; shade:
    P10--P90).
    One shared block is a single autonomous field $\dot x = f(x)$; nine independent
    blocks switch the field at every integer, $\dot x = f_{\lfloor t\rfloor}(x)$.}
    \label{fig:teaser}
\end{figure*}

Residual connections~\citep{he2016resnet} made very deep networks trainable by
letting each block add a correction to its input, $x_{t+1} = x_t+f(x_t)$.
That update has the form of one explicit Euler step of an
ODE~\citep{e2017proposal,haber2017stable,lu2018beyond}, a reading that inspired
Neural ODEs~\citep{chen2019neuralordinarydifferentialequations}.
Whether a \emph{trained} stack behaves as an integrator is debated:
\citet{queiruga2020continuousindepthneuralnetworks} already treat residual stages as
piecewise-constant in depth and argue that standard ResNets are not meaningful
integrators beyond the syntactic analogy;
\citet{sander2022residualneuralnetworksdiscretize} show that the gap to a Neural ODE
need not vanish unless the residual maps vary smoothly in depth;
\citet{cohen2021scaling} find that the deep limit can be an ODE, an SDE or neither;
and \citet{marion2024implicit} prove that a ResNet initialised as a Neural ODE
discretisation remains one under gradient flow in the large-depth limit.

We refine trained residual stages at inference and use the refined path as a probe.
Write $R$ for the number of applications of each block with step $\Delta t{=}1/R$, so
that the integration horizon $T{=}n$ of an $n$-block stage is kept and nothing is
retrained.
Convergence itself is not the claim: any Lipschitz residual field has a continuous
limit (\cref{app:random-init}).
What matters is that the limit stays usable and that the path is faithful to the
trained network.
Refined $128$-fold, ConvNeXt, Swin and ResNet lose less than \refineLossBound{}
ImageNet top-1 point, whereas changing $T$ collapses every network
(\cref{sec:usable-limit}): the horizon matters, the resolution does not.
On the untied ConvNeXt-T stage, Gram statistics of the block increments agree between
$R{=}1$ and $R{=}100$ to within $\gramFidelityTol$; on the tied stage the order is
kept while the path straightens ($\strTiedNative\!\to\!\strTied$).
The stage is a composition of one ODE per block, not one ODE with weights smooth in
depth: bilinear blending of consecutive block weights costs $\bilinearDropLow$ to
$\bilinearDropHigh$ points (\cref{app:bilinear}).
The piecewise-constant reading already appears in Queiruga et al.; our novelty is
empirical: modern networks already trained, without retraining, and what that flow
looks like.

The same probe separates two transports behind the algebra $x+f(x)$
(\cref{fig:teaser}).
In ConvNeXt-T the field switches at every block boundary, where the heading turns by
about $\turnMean^\circ$ ($\turnLow^\circ$ to $\turnHigh^\circ$), and the nine blocks write
nearly orthogonal, positively correlated directions (consecutive cosine $\cosUntied$,
against $\cosRandom$ for random blocks of matched strength and $\cosTied$ for the
tied stage) that later blocks essentially never reverse: survival
$s_k\ge\sMinUntied$ for every image and block, so the opposed fraction is
$E{=}\EUntied$ (\cref{sec:nine-directions}).
Straightness sits at $\strUntied$, between random ($\strRandom$) and tied
($\strTied$); writing $d=\|x_T-x_0\|$, $C$ for the sum of block chords and $L$ for
arc length, straightness $= (d/C)\,(C/L)$ with $C/L{=}\intraChordArcUntied$, so the
detour is made between blocks.
Alignment of each increment with the destination rises from $\alignFirstUntied$ to
$\alignLastUntied$, and the half-progress time is $t_{50}{=}\tFiftyUntied$ against
$\tFiftyTied$ (tied) and $\tFiftyRandom$ (random).
This staircase is specific to ConvNeXt: Swin is coherent and the ResNets reverse
(\cref{app:arch-transport}).

Weight tying turns the stage into one autonomous flow with search, expansion and
refinement phases.
A frozen decoder reads that state much earlier: native prefixes give
$\prefixTiedThree\%$ top-1 at $t{=}3$ against $\prefixUntiedThree\%$, and
$\prefixTiedFive\%$ against $\prefixUntiedFive\%$ at $t{=}5$
(\cref{sec:buys-costs}).
The frozen decoder is the right measure of early exit without training extra heads;
a low score still does not imply that early features lack information.
Sharing costs $\accGapTied$ points with $\paramsTiedFracFewer\%$ fewer parameters
(two runs per model, one recipe), and tripling the applications of the shared block
($27$ applications, same parameters) reaches only $\accTiedDTwentySeven\%$, recovering
none of the gap: the price looks like autonomy, not depth
(\cref{sec:weight_tied,sec:buys-costs}).

Our contributions are:
\begin{itemize}
    \item \textbf{Refinement as a faithful probe} and the switched-flow picture of a
    trained residual stage (\cref{sec:method}).
    \item \textbf{Basis-independent transport statistics}, with a random baseline of
    matched strength and a straightness decomposition into between-block and
    within-block parts (\cref{sec:nine-directions}).
    \item \textbf{Weight tying as an autonomous, anytime flow}, whose accuracy cost
    is autonomy rather than depth (\cref{sec:weight_tied,sec:buys-costs}).
\end{itemize}

\section{Related Work}
\label{sec:rel_work}

\paragraph{Residual networks as discretised ODEs.}
A residual update $x+f(x)$~\citep{he2016resnet} is one explicit Euler step of an
ODE~\citep{e2017proposal,haber2017stable,lu2018beyond}, a reading that led to
Neural ODEs~\citep{chen2019neuralordinarydifferentialequations}, multi-level
training~\citep{chang2018multilevel} and continuous-in-depth
architectures~\citep{queiruga2020continuousindepthneuralnetworks}.
Whether a trained ResNet behaves as such a discretisation is debated
\citep{queiruga2020continuousindepthneuralnetworks,sander2022residualneuralnetworksdiscretize,
cohen2021scaling,marion2024implicit}.
Those works train continuous models or study growing depth; we refine already
trained standard networks at a fixed horizon and use the refined path as a probe.
The piecewise-constant-in-depth schedule is already the modelling choice of
\citet{queiruga2020continuousindepthneuralnetworks}; we take it as given and ask what
the flow of modern trained stages looks like.

\paragraph{Weight sharing and looping in depth.}
Sharing one residual block across depth links ResNets to recurrent
networks~\citep{liao2016bridging}; sharing convolutions or soft parameters across
blocks yields compact CNNs~\citep{sharesnet,savarese2019learning}.
Universal and looped transformers reuse one layer or a block of
layers~\citep{dehghani2019universal,giannou2023looped}, ALBERT shares all
layers~\citep{lan2020albert} and partial sharing trades parameters against
accuracy~\citep{takase2021lessons,bae2024relaxed}.
Iterating a shared block beyond its training depth degrades unless the model recalls
the input and is trained with a random number of
iterations~\citep{bansal2022endtoend,geiping2025recurrent}; deep equilibrium models
solve for a fixed point instead~\citep{bai2019deep}.
For us weight tying is a control that turns a switched stack into one autonomous field.

\paragraph{Early exit and anytime inference.}
BranchyNet~\citep{teerapittayanon2016branchynet}, multi-scale dense
nets~\citep{huang2018multiscaledense} and shallow-deep
networks~\citep{kaya2019shallowdeep} attach trained intermediate classifiers so that
easy examples can leave early.
We instead decode prefixes of a weight-tied stage with that stage's own frozen
downsample, stage~4 and head: the tied stage is anytime without extra heads.
A low early score still does not mean that early features lack information; it means
that they are not yet in the region the decoder was trained on.

\paragraph{Iterative refinement and robustness across depth.}
Residual networks tolerate dropping or reordering blocks, behave like ensembles of
shallow paths~\citep{veit2016residualnetworksbehavelike,huang2016stochastic} and have
been read as iterative estimators of one
representation~\citep{greff2017highway,jastrzebski2018iterative}.
The tied stage behaves consistently with that reading; the untied ConvNeXt-T stage
does not, which we present as consistent with those works rather than as a proof of
them.
Middle layers of language models can be skipped or swapped with graceful degradation,
although repeating one middle layer is harmful~\citep{sun2025painters,lad2025robustness},
and deep layers can be pruned with light fine-tuning~\citep{gromov2024unreasonable}.

\paragraph{Geometry of representations along depth.}
Deep networks gradually untangle and flatten the data
manifold~\citep{bengio2013representation,dicarlo2007untangling,brahma2016why,
hauser2017principles,naitzat2020topology,cohen2020separability}, whose intrinsic
dimension changes with depth~\citep{ansuini2019intrinsic,valeriani2023geometry}.
Representation trajectories straighten in human perception of
videos~\citep{henaff2019perceptual} and in language
models~\citep{hosseini2023straighten}, and the residual stream of transformers has been
analysed through its velocity, acceleration and turning
angles~\citep{fernando2025transformerdynamics,pandey2026trajectorygeometrytransformerrepresentations}.
Those analyses sample one point per layer; refinement gives hundreds per block and
separates the motion within blocks from the jumps between them.
Centered kernel alignment and related Gram comparisons measure similarity of neural
representations~\citep{kornblith2019similarity}; we use the Gram matrix of block
\emph{increments} as a basis-independent summary of transport.
Outlier features, massive activations in language
models~\citep{sun2024massiveactivationslargelanguage,pmlr-v306-sun26d} and high-norm
tokens in vision transformers~\citep{darcet2024vision}, dominate geometric statistics;
we find their analogues in ConvNeXt and Swin and exclude them.

\section{Refining Residual Stages}
\label{sec:method}

We read a residual vision network as a three-part map: stem, stage~1 and stage~2
encode the image into a latent state $x_0$; the deepest residual stage transports
$x_0$ to a state $x_T$; stage~4 and the head decode $x_T$ into logits.
We study that middle transport, stage~3 of ConvNeXt~\citep{liu2022convnext},
Swin~\citep{liu2021swin} and ResNet~\citep{he2016resnet}.
It holds most of the residual depth (nine of the eighteen blocks of ConvNeXt-T),
keeps one representation and spatial resolution and has enough blocks to study
dynamics.

\subsection{Setup}
\label{sec:setup}

Write the residual of block $i$ as $f_i(x)=\mathrm{block}_i(x)-x$.
Over a stage of $n$ blocks starting from the output $x_0$ of the previous stage, the
native network takes one Euler step of size $1$ per block,
\begin{equation}
    x_{i+1} \;=\; x_i + f_i(x_i),
    \qquad
    x_n \;=\; x_0 + \sum_{i=0}^{n-1} f_i(x_i).
    \label{eq:euler-stage}
\end{equation}
We take the $n$ blocks as the trained horizon $T{=}n$ and read each block as a field
integrated over its own unit of depth, so that the continuous object
behind~\eqref{eq:euler-stage} is
\begin{equation}
    x_{i+1} \;=\; x_i + \int_{i}^{i+1} f_i\bigl(x(t)\bigr)\,dt,
    \qquad T \;=\; n,
    \label{eq:sum-of-integrals}
\end{equation}
a switched system in the control sense~\citep{liberzon2003switching}, with the
piecewise-constant schedule $\theta_t=\theta_{\lfloor t\rfloor}$.
Per-block step sizes are absorbed into the learned weights, so integrating each block
over one unit of depth matches the step the model has internalised.
In a weight-tied stage $f_i\equiv f$ and~\eqref{eq:sum-of-integrals} collapses to a
single autonomous ODE,
\begin{equation}
    x_T \;=\; x_0 + \int_{0}^{T} f\bigl(x(t)\bigr)\,dt,
    \qquad T \;=\; n.
    \label{eq:weight-tied-ode}
\end{equation}

\paragraph{Repetitions $R$.}
We refine with one parameter $R$: each block is applied $R$ times with step
$\Delta t{=}1/R$, so that $T{=}nR\,\Delta t{=}n$ is kept and only the resolution
changes,
\begin{equation}
    x_T \;=\; x_0 + \sum_{i=0}^{n-1} \sum_{r=0}^{R-1} \Delta t\, f_i\bigl(x_{i + r\Delta t}\bigr).
    \label{eq:refined-stage}
\end{equation}
For a weight-tied stage $R$ means $nR$ applications of the shared block.
$R{=}1$ recovers the native network; as $R$ grows the scheme approaches
\eqref{eq:sum-of-integrals}, and we also compare Midpoint (RK2) and RK4 on the same
horizon.
Nothing is retrained.
Refinement converges for any Lipschitz residual field, trained or random
(\cref{app:random-init}), so the question is what the limit keeps and how the path
is organised.

\subsection{The limit is usable; the horizon matters, not the resolution}
\label{sec:usable-limit}

\begin{figure*}[t]
    \centering
    \includegraphics[width=\textwidth]{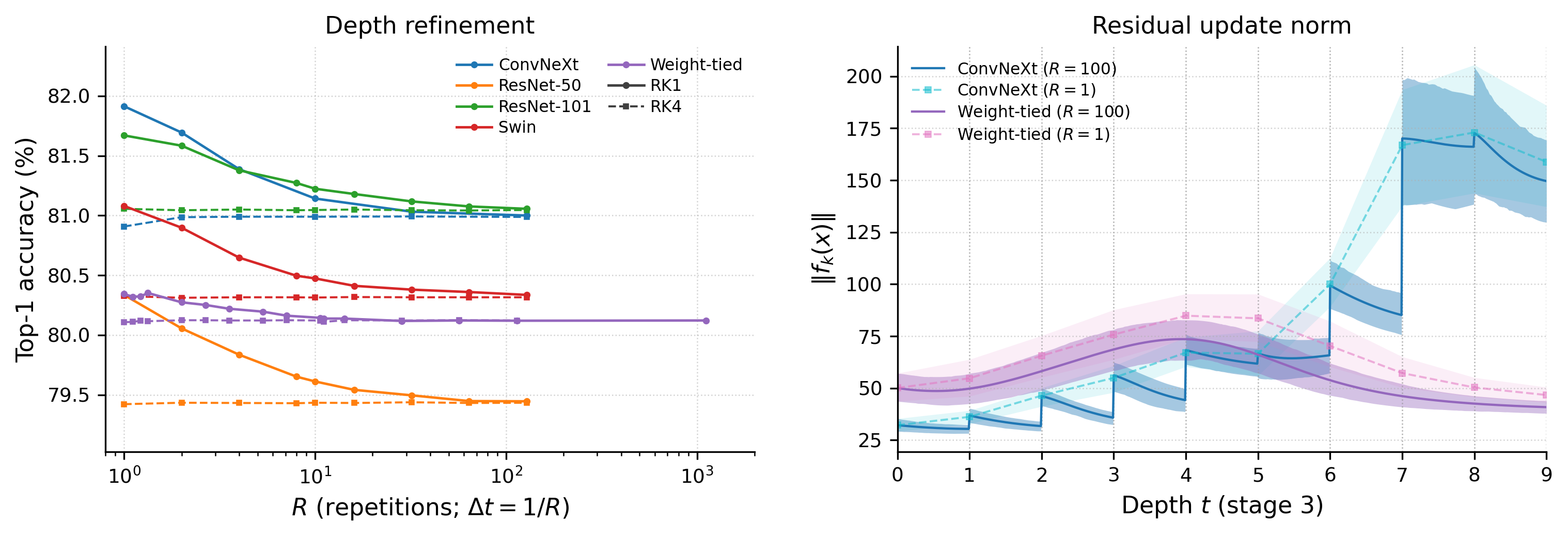}
    \caption{\textbf{Left:} top-1 against repetitions $R$ (solid: Euler; dashed: RK4),
    with $\Delta t{=}1/R$ so that $T{=}n$ is kept
    (weight-tied: $nR$ applications of the shared block).
    \textbf{Right:} residual norm $\|f(x)\|$ along stage~3
    (mean and P5--P95 over 500 images; two dominant channels removed; first runs).
    The untied field is piecewise constant in
    depth; the weight-tied model is a single smooth autonomous field.}
    \label{fig:refinement}
\end{figure*}

\begin{table}[t]
    \centering
    \caption{Euler refinement with $\Delta t{=}1/R$ ($T$ kept), ImageNet top-1 (\%).
    For the weight-tied model $R$ means $9R$ applications of the shared block.
    ODE limit: RK4 at $R{=}128$ (tied: $1024$ steps).
    CNX-T and Tied: first run of each (\cref{sec:weight_tied}); the second runs are in
    \cref{app:seeds}.}
    \label{tab:r-ablation}
    \small
    \setlength{\tabcolsep}{2.8pt}
    \resizebox{\linewidth}{!}{%
    \begin{tabular}{lrrrrr}
        \toprule
        $R$ ($\Delta t$) & CNX-T & Swin-T & R-50 & R-101 & Tied \\
        \midrule
        $1$ ($1$)       & \accUntiedSZero & \accSwin & \accRFifty & \accROneOhOne & \accTiedSZero \\
        $2$ ($0.5$)     & 81.69 & 80.90 & 80.06 & 81.58 & 80.27 \\
        $4$ ($0.25$)    & 81.39 & 80.65 & 79.84 & 81.38 & 80.21 \\
        $10$ ($0.1$)    & 81.14 & 80.47 & 79.61 & 81.22 & 80.13 \\
        $32$ ($0.03$)   & 81.03 & 80.38 & 79.50 & 81.12 & 80.11 \\
        $128$ ($0.008$) & 81.00 & 80.34 & 79.45 & 81.06 & \odeTied \\
        \midrule
        ODE limit       & \odeUntied & \odeSwin & \odeRFifty & \odeROneOhOne & \odeTied \\
        Gap ($R{=}1\!\to$ODE) & $-\gapUntiedODE$ & $-\gapSwinODE$ & $-\gapRFiftyODE$ & $-\gapROneOhOneODE$ & $-\gapTiedODE$ \\
        \bottomrule
    \end{tabular}%
    }
\end{table}

We refine our ConvNeXt-T and weight-tied ConvNeXt-T, and the torchvision Swin-T
(\texttt{IMAGENET1K\_V1}), ResNet-50 and ResNet-101 (\texttt{IMAGENET1K\_V2})
(\cref{fig:refinement}, left; \cref{tab:r-ablation}).
All models are evaluated on the full validation set with one transform (resize to $256$,
bilinear, centre crop $224$), so the torchvision models score slightly differently from
their reported $81.47$, $80.86$ and $81.89\%$, which use their own resize.
Accuracy decreases monotonically with $R$ and plateaus at a limit that Euler,
Midpoint and RK4 share once the step is fine enough (\cref{app:solvers}); the
endpoints themselves agree to within $0.25^\circ$ (\cref{app:solver-endpoints}).
The limit costs $\gapTiedODE$ to $\gapUntiedODE$ points.
The second ConvNeXt-T and tied runs refine the same way, with gaps of
$\gapUntiedODESOne$ and $\gapTiedODESOne$ points: the size of the gap varies between
runs, but in both pairs the untied stage loses more than the tied one
(\cref{app:seeds}).
The native network is the best point of every sweep and is \emph{not} at the limit:
RK4 with the nine native unit steps already lands on it, to within $0.1$ points.
The decoder is tuned to the state produced by one Euler step of size $1$, not to the
flow that step approximates.

Repeating blocks without shrinking the step ($R{=}10$ or $100$ with $\Delta t{=}1$)
collapses every model to $0.08$--$1.03\%$ top-1, and the weight-tied network collapses
in the same way when $T$ leaves the trained horizon (\cref{app:solvers}), as recurrent
networks iterated past their training depth do~\citep{bansal2022endtoend}.
Even $R{=}3$ with $\Delta t{=}1$ ($T{=}27$) drops ConvNeXt-T to $17.8\%$.
With large steps at $T{=}9$ the tied model needs a higher-order solver: with $4$
steps, RK4 reaches $78.9\%$ and Euler $67.8\%$.
Those coarse steps evidence the horizon; they are not a general compute advantage of
the tied stage (\cref{app:solvers}).

\subsection{Fidelity and the switched picture}
\label{sec:fidelity}

Near-baseline accuracy does not mean that $R$ steps of size $1/R$ reproduce the unit
step.
On ConvNeXt-T the refined endpoint ($R{=}100$) sits $\angleUntiedRefine^\circ$ from the
native one, with a relative distance of $\relDistUntied$, mostly a rotation; on the
weight-tied model the gap is $\angleTiedRefine^\circ$ and $\relDistTied$
(\cref{app:solver-endpoints}; \cref{fig:refinement}, right).
The untied gap accumulates block after block, whereas the tied one stops growing after
two or three steps.
Stage~4 and the head nevertheless classify the refined state at a small cost.

The refined path is faithful to the native network in the statistics that matter for
transport.
On the untied stage, straightness and consecutive cosine at $R{=}1$ and $R{=}100$ agree
to within $\gramFidelityTol$ (\cref{tab:coherence}).
On the tied stage the order of the three regimes is preserved while the path
straightens ($\strTiedNative\!\to\!\strTied$), as a single autonomous field should under
refinement.
Together with the usable limit, this is the sense in which the probe is faithful: the
horizon is kept, the decoder still reads the state, and the Gram geometry of the
trained stage is recovered.

The same measurements give the switched picture.
The residual norm of an untied stage jumps at every block boundary
(\cref{fig:refinement}, right), and replacing the piecewise-constant schedule by a
bilinear blend of consecutive block weights costs $\bilinearDropLow$ to
$\bilinearDropHigh$ points on every architecture (\cref{app:bilinear}).
Each trained block is meant for its own unit of depth: a stage is a composition of one
ODE per block, not one ODE with weights smooth in depth.

\section{One Flow or Nine Directions}
\label{sec:one-flow}

\subsection{The weight-tied control}
\label{sec:weight_tied}

To separate what depends on having nine independent blocks from what depends only on
the residual form, we train a ConvNeXt-T whose stage~3 applies one shared block nine
times.
Reusing blocks of a model that was trained with distinct blocks tests a different
object, and fails (\cref{app:block-ops}); here the stage is \emph{trained} to use a
single function.
Both models are trained by us on ImageNet-1k for $300$ epochs with one recipe:
the same augmentation, regularisation, optimiser, peak learning rate
($1{\times}10^{-3}$, the linear scaling of the official recipe to our batch of $1024$)
and schedule (\cref{app:training}).
We train each model twice; the tied pair agrees to $0.04$ points and the untied pair to
$0.31$.

The untied ConvNeXt-T reaches $\accUntied\%$ top-1 with $\paramsUntied$M parameters
(runs: $\accUntiedSOne$ and $\accUntiedSZero$), close to the $82.1\%$ of the original
recipe~\citep{liu2022convnext}, which uses a batch of $4096$.
The weight-tied model reaches $\accTied\%$ with $\paramsTied$M parameters
($\accTiedSZero$ and $\accTiedSOne$; $\paramsTiedFracFewer\%$ fewer parameters,
$-\accGapTied$ points, $\accGapTiedLow$ to $\accGapTiedHigh$ over the four pairings),
and sharing one block per stage in all four stages reaches $\accAllTied\%$ with
$\paramsAllTied$M ($\paramsAllFracFewer\%$ fewer, $-\accGapAllTied$ points; single run).
Tripling the applications of the same shared block, still with the tied parameter
count, yields a stage of $27$ unit steps trained from scratch at $T{=}27$,
$\Delta t{=}1$ (\cref{app:training}).
That single run reaches $\accTiedDTwentySeven\%$ top-1, $\accRecoveryDTwentySeven$ points
relative to the $9$-step tied stage and below both tied runs, so it recovers none of the
$\accGapTied$-point gap to the untied model.
Nine independent blocks buy $\accGapTied$ points over one block applied nine times, and
extra depth with the same field buys none of them.
All probes below use one checkpoint per model: the first untied run
($\accUntiedSZero\%$) and the first tied run ($\accTiedSZero\%$).
The tied stage is a clean autonomous ODE $\dot x=f(x)$ over $T{=}9$, and we use it as
the control against which the switched stack is read.

\subsection{Kinematics}
\label{sec:geometrical_analysis}

\paragraph{Massive activations.}
\label{sec:massive_activations}
In every ConvNeXt model one stage-3 channel exceeds all others by more than an order
of magnitude (channel $236$ tied, $227$ untied), and in Swin the four corner tokens
do~\citep{sun2024massiveactivationslargelanguage,darcet2024vision}; ResNet shows no
such outlier.
The network relies on the ConvNeXt channel (zeroing it costs $\massiveZeroCost$ points,
a random channel at most $\randomChannelCost$), but it would dominate every geometric
statistic.
The second-largest channel is functionally inert in all five ConvNeXt models: zeroing
it, or replacing it by its mean, at the stage-3 exit changes top-1 by at most
$\secondChannelCost$ points, as a random channel does.
In one of the two untied runs, however, the last block writes into it half of the
stage-3 exit energy (\cref{app:seeds}).
We therefore remove from all geometric measurements of every model the two channels
with the largest mean energy at the stage-3 exit, the same two in every measurement,
and leave the forward pass unchanged; removing only the first gives the same
picture on the other four models (\cref{app:seeds,app:massive-activations}).

\begin{figure*}[t]
    \centering
    \includegraphics[width=\textwidth]{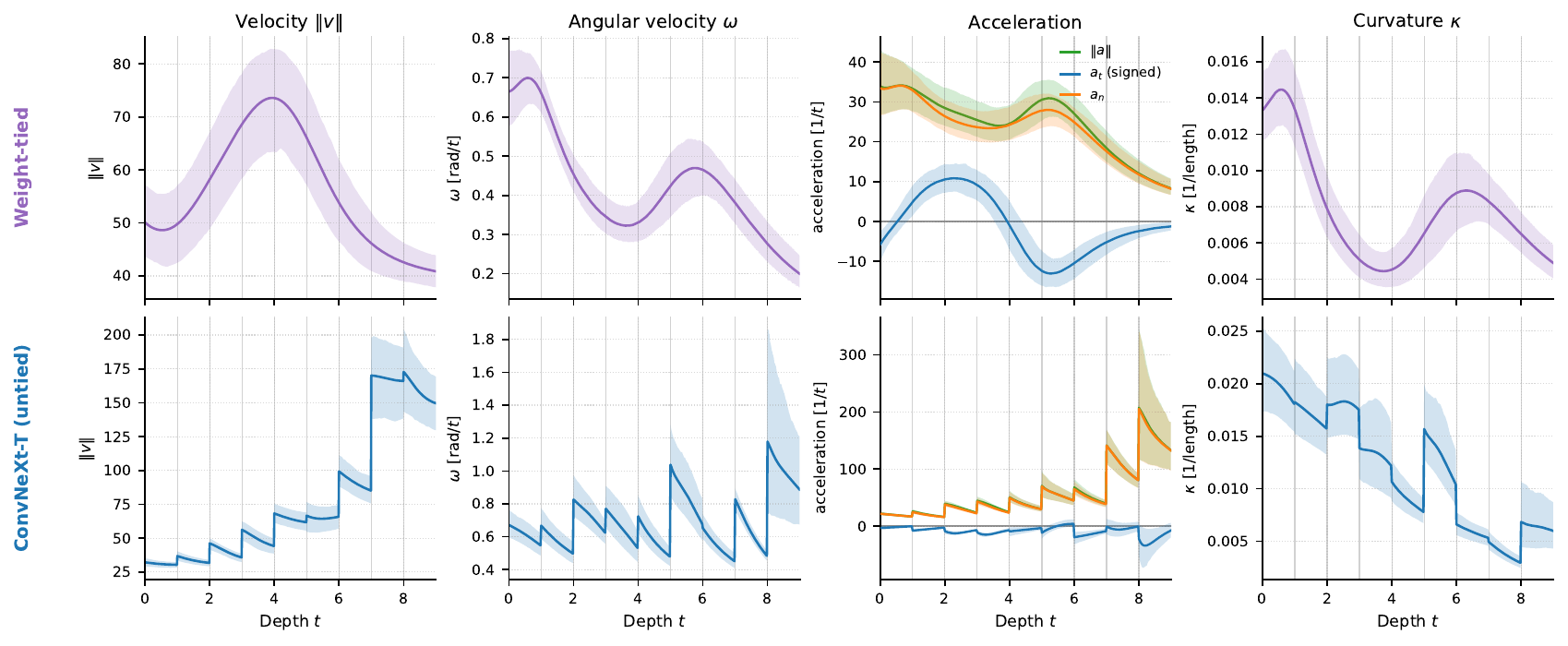}
    \caption{Stage-3 kinematics over $T{=}9$ ($R{=}100$, Euler $\Delta t{=}0.01$;
    two dominant channels removed; mean and P5--P95 over $N{=}500$).
    \textbf{Top:} weight-tied ConvNeXt.
    \textbf{Bottom:} untied ConvNeXt-T.
    Columns: speed $\|v\|$, angular velocity $\omega$, acceleration
    $(\|a\|,a_t,a_n)$, curvature $\kappa{=}a_n/\|v\|^2$.
    On the untied row, pairs of micro-steps that straddle a block boundary are omitted
    from $\omega$, $a$ and $\kappa$: there $v$ is discontinuous and finite differences
    diverge as $\Delta t\!\to\!0$.}
    \label{fig:kinematics-compare}
\end{figure*}

\paragraph{Kinematics.}
On refined trajectories ($R{=}100$, $\Delta t{=}0.01$, $N{=}500$) we measure the speed
$\|v\|$, the angular velocity $\omega$ of the heading $\hat v$, the split of the
acceleration into a tangential part $a_t=\langle\hat v,a\rangle$ and a normal part
$a_n$ and the curvature $\kappa=a_n/\|v\|^2$
(\cref{fig:kinematics-compare,tab:kinematics}).
Curvature is read against the arc travelled per unit of depth,
$s\approx\|v\|\Delta t$: the heading turns by
$\Delta\theta\approx\kappa\|v\|\Delta t$ (equivalently $\omega\Delta t$).
A value $\kappa\sim 10^{-2}$ with $\|v\|$ of tens still turns the heading by tens of
degrees over a block.
Earlier work measures turning angles between consecutive layers or
frames~\citep{henaff2019perceptual,hosseini2023straighten,pandey2026trajectorygeometrytransformerrepresentations};
refinement gives them within a block.

\begin{table}[t]
    \centering
    \caption{Stage-3 kinematics ($R{=}100$, $N{=}500$, two dominant channels removed).
    Untied values inside blocks; sign flips: share of coordinates of $v$ that change
    sign across one micro-step.}
    \label{tab:kinematics}
    \small
    \setlength{\tabcolsep}{3pt}
    \resizebox{\linewidth}{!}{%
    \begin{tabular}{lcc}
        \toprule
        & Tied & Untied \\
        \midrule
        $\|v\|$                 & peak $73.6$ at $t{=}3.93$ & $30.9\to172.7$ in steps \\
        $\omega$ (rad$/t$)      & peak $0.70$ at $t{=}0.58$ & $0.65$--$1.18\to0.45$--$0.89$ \\
        $\kappa$ ($10^{-3}$)    & $14.5$, min $4.4$ at $t{=}3.74$ & $21.0$ (block 0), $6.4$ (block 8) \\
        $a_n/\|a\|$             & $0.95$ & $0.97$ \\
        $\|a\|$, first$\to$last & $34.0\to8.3$ & $21.9\to133.0$ \\
        turn at boundary        & -- & $\turnLow$--$\turnHigh^\circ$ \\
        sign flips, switch      & -- & $\signFlipBoundary\%$ \\
        sign flips, inside      & $\signFlipInsideTied\%$ & $\signFlipInsideUntied\%$ \\
        \bottomrule
    \end{tabular}%
    }
\end{table}

\paragraph{The tied stage searches, expands and refines.}
The shared field traces one arc in three phases (\cref{fig:kinematics-compare}, top).
Early on the speed is moderate while $\omega$ and $\kappa$ peak
($0.70\,\mathrm{rad}/t$ at $t{=}0.58$), so the heading turns by about $40^\circ$ per
unit of depth: small steps that keep changing direction.
The tangential acceleration then turns positive, peaks at $t{=}2.28$ and crosses zero
at $t{=}3.93$, where the speed peaks; $\kappa$ reaches its minimum just before
($4.4{\times}10^{-3}$ at $t{=}3.74$, about $18^\circ$ per unit of depth).
The tangent still carries $26\%$ of $\|a\|$, a large share in a $75{,}000$-dimensional
state, but $a_n$ never vanishes.
After mid-horizon the field brakes ($a_t$ is most negative at $t{=}5.29$), the speed
falls and $\omega$ rebounds near $t{=}5.8$.
At $t{=}9$ the speed is still $40.9$ with $\omega{=}0.20$: the state is coasting, not
at a fixed point, which is consistent with the collapse when the integration continues
past $T$ (\cref{sec:usable-limit}).

\paragraph{The untied stage is a switched staircase.}
The untied ConvNeXt-T has no such arc (\cref{fig:kinematics-compare}, bottom).
At each integer the next block replaces the field and the heading jumps by
$\turnLow^\circ$ to $\turnHigh^\circ$ ($\turnMean^\circ$ on average) in a single
micro-step.
The large $\omega$ spikes at those boundaries are not turns of a hundred radians:
they are $\arccos\langle\hat v_d,\hat v_{d+1}\rangle/\Delta t$ on one micro-step of
$\Delta t{=}0.01$, so the heading jump is $\omega\Delta t\approx
\omegaDtTurnLow$--$\omegaDtTurnHigh\,\mathrm{rad}$
($\turnLow^\circ$--$\turnHigh^\circ$).
Dividing a finite angle by a vanishing step is why the spikes explode; they only record
that neighbouring blocks do not share a direction.
At the switch, $\signFlipBoundary\%$ of the coordinates of $v$ change sign, against
$\signFlipInsideUntied\%$ per micro-step inside a block and $\signFlipInsideTied\%$ in
the tied model, which has no boundaries.
Inside a block the motion is short: $\omega$ starts at $0.65$--$1.18$ and settles at
$0.45$--$0.89$, and $\kappa$ falls from $2.1{\times}10^{-2}$ in the first block to
$6.4{\times}10^{-3}$ in the last as the speed grows.
The speed envelope rises in steps, from $30.9$ in the first block to $172.7$ at the
start of the last, with no stage-wide acceleration and braking.
The path is therefore a chain of nine shallow arcs joined by near-orthogonal turns;
\cref{sec:nine-directions} measures how these pieces add up.

\subsection{Nine directions}
\label{sec:nine-directions}
\label{sec:coherence}

\begin{figure*}[t]
    \centering
    \includegraphics[width=\textwidth]{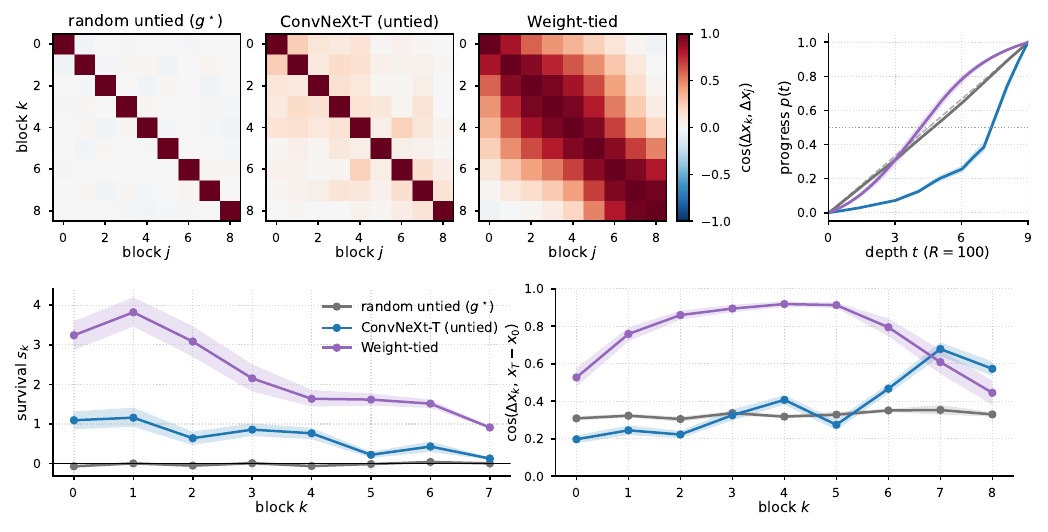}
    \caption{Basis-independent transport statistics of stage~3 ($R{=}100$, $N{=}500$,
    two dominant channels removed).
    \textbf{Top left:} mean cosine between block increments $\Delta x_j$ and
    $\Delta x_k$ for a random untied stage of matched strength, the untied ConvNeXt-T
    and the weight-tied model.
    \textbf{Top right:} progress $p(t)$ along the chord $x_T-x_0$ (dashed: diagonal).
    \textbf{Bottom left:} survival $s_k$, the net projection of all later increments on
    $\Delta x_k$ in units of $\|\Delta x_k\|^2$ ($s_k<0$: later blocks oppose block $k$).
    \textbf{Bottom right:} alignment of each increment with the total displacement.
    Bands: P10--P90 over images.}
    \label{fig:transport}
\end{figure*}

The untied heading turns by $\turnMean^\circ$ at every boundary.
That alone does not say whether the nine blocks cooperate, ignore each other or work
against each other, and per-coordinate statistics cannot settle it, because the
feature basis is not privileged: rotating the channels changes them while leaving the
network's function intact (\cref{app:per-coordinate}).
We therefore use only quantities that depend on the Gram matrix of the block
increments, $G_{jk}=\langle\Delta x_j,\Delta x_k\rangle$ with
$\Delta x_k=x(k{+}1)-x(k)$, which is invariant to any orthogonal change of basis.
We compare three stages on the same $500$ validation images (one image from each of
$500$ classes drawn at random, seed $0$; two dominant channels removed,
\cref{sec:massive_activations}): the weight-tied
and untied ConvNeXt-T, and a \emph{random} untied stage with Xavier weights whose gain
$g^\ast{=}1.35$ matches the per-block field strength $\|\Delta x_k\|/\|x_k\|$ of the
trained untied model.
\Cref{tab:coherence} collects the statistics and \cref{fig:transport} shows them per
block.

\begin{table}[t]
    \centering
    \caption{Basis-independent transport statistics of stage~3, mean over $500$ images
    (std across images $\le 0.021$ for straightness and $\le 0.034$ for cosines; two
    dominant channels removed; first runs, second runs in \cref{app:seeds}).
    Str.: $\|x_T-x_0\|$ over path length (arc at $R{=}100$, chords at $R{=}1$);
    chords: $\|x_T-x_0\|$ over the sum of block chords;
    $\overline{\cos}$: mean off-diagonal cosine;
    $E$: opposed fraction; align: mean $\cos(\Delta x_k,x_T-x_0)$;
    $t_{50}$: first $t$ with $p(t)\ge 0.5$.}
    \label{tab:coherence}
    \scriptsize
    \setlength{\tabcolsep}{2.2pt}
    \resizebox{\linewidth}{!}{%
    \begin{tabular}{lrrrrrrrrr}
        \toprule
        & Str. & chords & $\cos_{k,k+1}$ & $\cos_{k,k+2}$ & $\overline{\cos}$ & $\min s_k$ & $E$ & align & $t_{50}$ \\
        \midrule
        Random $R{=}1$   & 0.330 & 0.330 & 0.001 & 0.002 & $-0.002$ & $-0.18$ & 0.022 & 0.330 & -- \\
        Random $R{=}100$ & 0.324 & 0.329 & $-0.001$ & $-0.001$ & $-0.004$ & $-0.19$ & 0.026 & 0.328 & \tFiftyRandom \\
        Untied $R{=}1$   & 0.471 & 0.471 & 0.133 & 0.121 & 0.080 & $-0.01$ & \EUntied & 0.376 & -- \\
        Untied $R{=}100$ & 0.463 & 0.472 & 0.131 & 0.124 & 0.082 & 0.01 & \EUntied & 0.377 & \tFiftyUntied \\
        Tied $R{=}1$     & 0.705 & 0.705 & 0.761 & 0.564 & 0.390 & 0.58 & \EUntied & 0.672 & -- \\
        Tied $R{=}100$   & 0.768 & 0.774 & 0.919 & 0.736 & 0.509 & 0.84 & \EUntied & 0.747 & \tFiftyTied \\
        \bottomrule
    \end{tabular}%
    }
\end{table}

\paragraph{Untied blocks write nearly orthogonal directions.}
Random residual blocks of matched strength write mutually orthogonal increments:
every off-diagonal cosine is $\cosRandom$ (\cref{fig:transport}, top left).
The trained untied blocks are not random: consecutive increments have cosine
$\cosUntied$ and increments two blocks apart $0.12$, all positive.
They are still far from the tied field, where consecutive increments have cosine
$\cosTied$ and remain correlated across the whole stage.
Each untied block therefore writes mostly in a new direction, slightly biased toward
the directions of its neighbours.

\paragraph{No block is erased.}
The survival $s_k=\sum_{j>k}G_{kj}/G_{kk}$ measures what later blocks do along the
direction of block $k$: $s_k>0$ means they continue it, $s_k<0$ that they move against
it and $s_k\le-1$ that they remove it entirely.
In the untied model $s_k\ge\sMinUntied$ for every image and every block, so the
opposed fraction $E$, the mass-weighted share of increments that later blocks reverse,
is $\EUntied$; in the second run fewer than $0.1\%$ of image and block pairs have
$s_k<0$ and $E<0.001$ (\cref{app:seeds}).
Random blocks, by contrast, have $s_k<0$ in $61\%$ of the image and block pairs.
The untied stage is thus a staircase: each block adds a new, mostly orthogonal step
that no later block takes back.

\paragraph{A straightness ladder.}
Write $d=\|x_T-x_0\|$, $C=\sum_k\|\Delta x_k\|$ for the sum of block chords and $L$ for
the arc length of the refined path.
Straightness decomposes as
\begin{equation}
    \frac{d}{L} \;=\; \frac{d}{C}\,\frac{C}{L}.
    \label{eq:straightness-decomp}
\end{equation}
The factor $d/C$ is the between-block contribution (how aligned the chords are); $C/L$
is the within-block contribution (how much each block bends relative to its chord).
Straightness orders the three stages: $\strRandom$ for random blocks, $\strUntied$ for
untied blocks and $\strTiedNative$ to $\strTied$ for the tied field.
Nine orthogonal steps of equal length would give $1/\sqrt 9{=}0.33$, which is where the
random stage sits.
For the untied stage $C/L{=}\intraChordArcUntied$, so the arc is only
$\arcOverChordsPct\%$ longer than the sum of block chords; random blocks turn by a
similar amount ($0.987$) and the tied field by less ($0.992$).
The detour of the untied stage is made between blocks, not within them.

Per-coordinate sign changes between consecutive blocks ($\approx 46\%$) are what any
basis gives under a consecutive cosine of $\cosUntied$ (\cref{app:per-coordinate});
they are not evidence that some blocks reverse others.

\paragraph{Alignment with the destination.}
Projecting the path on the chord $x_T-x_0$ shows when progress is made
(\cref{fig:transport}, top right).
The untied stage crosses half of its net displacement at $t_{50}{=}\tFiftyUntied$, the
tied one at $\tFiftyTied$ and the random one at $\tFiftyRandom$, close to the linear
$4.5$.
Per block, the alignment $\cos(\Delta x_k,x_T-x_0)$ of the untied increments rises
from $\alignFirstUntied$ in the first block to $\alignLastUntied$ in the eighth ($0.57$ in
the last), while
the random stage stays at $0.33$ and the tied field peaks at $0.92$ mid-stage
(\cref{fig:transport}, bottom right).
Early untied blocks write directions that are almost orthogonal to where the stage
ends; the last blocks write most of the final displacement.

\paragraph{Other architectures.}
The staircase is not universal (\cref{app:arch-transport}).
Swin-T stage~3 is coherent, with straightness $0.80$ ($0.67$ without the corner
tokens) against $0.42$ for random blocks and positive survival everywhere.
ResNet-50 and ResNet-101, whose stage-3 residual includes the ReLU after the sum, go the
other way: straightness $0.37$ and $0.16$, below their random baselines of $0.43$ and
$0.22$ to $0.23$, with genuine reversal ($E$ of $0.19$ and $0.24$ against about
$0.07$--$0.09$ for their random baselines).
We have not tested whether the post-sum ReLU explains that reversal.

\section{What the Smooth Flow Buys and What It Costs}
\label{sec:buys-costs}

\begin{figure}[t]
    \centering
    \includegraphics[width=\linewidth]{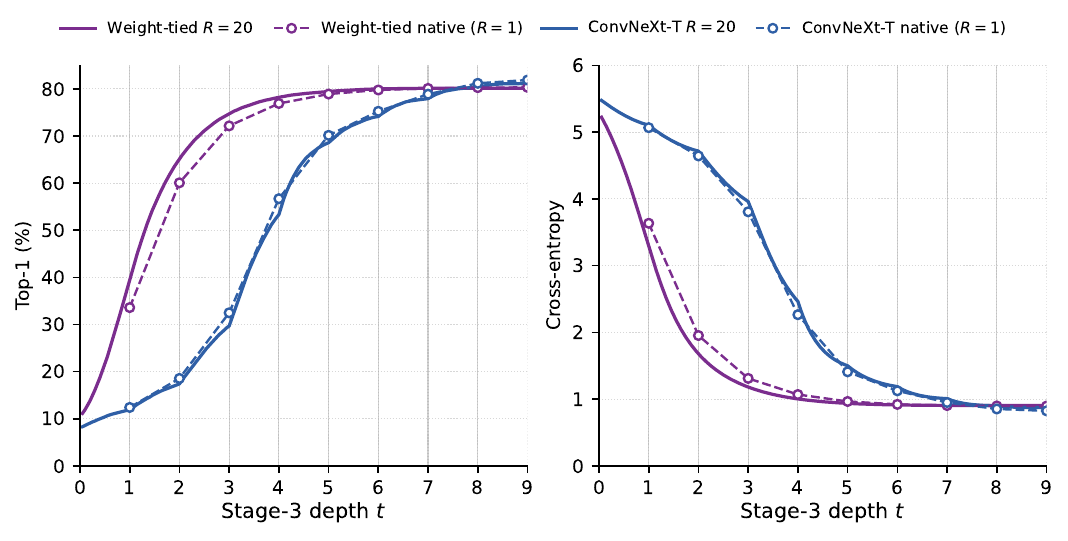}
    \caption{Top-1 (left) and cross-entropy (right) of each model's frozen stage~4 and
    head on stage-3 prefixes (full validation).
    Solid: refined path ($R{=}20$, $\Delta t{=}0.05$); open markers: native prefixes
    at block ends.
    The tied stage is readable much earlier; a low early score does not imply that early
    features lack information.}
    \label{fig:prefix-acc}
\end{figure}

\begin{figure}[t]
    \centering
    \includegraphics[width=\linewidth]{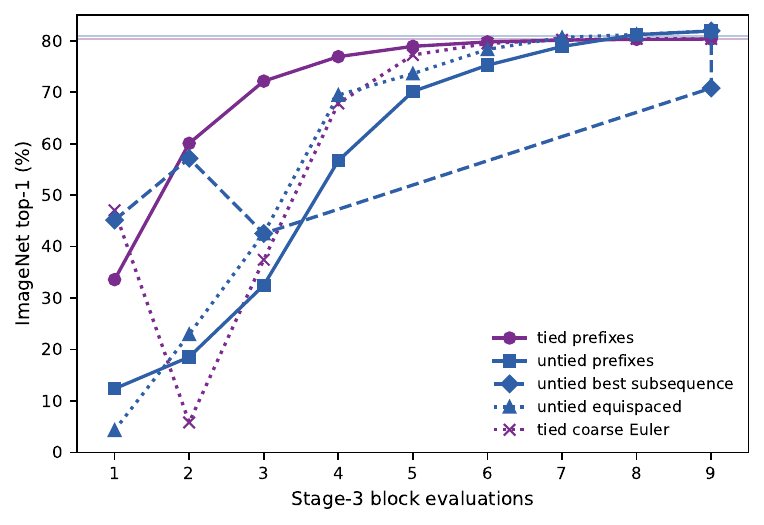}
    \caption{ImageNet top-1 against the number of stage-3 block evaluations (Euler
    counts $1$ per step), without retraining.
    Purple solid: native tied prefixes ($k{=}1{\ldots}9$).
    Blue solid: native untied prefixes.
    Blue dashed: selected untied subsequences from App.~\ref{app:block-ops}.
    Blue dotted: equispaced untied subsets
    $\mathrm{round}(\mathrm{linspace}(0,8,L))$ with $\Delta t{=}9/L$
    (\cref{tab:app-equispaced}).
    Purple dotted: coarse Euler of the tied stage at $T{=}9$
    (App.~\ref{app:solvers}).
    Horizontal lines: full-depth accuracy of each model.
    The tied stage dominates at few evaluations through its prefixes; the untied stage
    wins at nine; coarse Euler of the tied stage is not the way to save compute.}
    \label{fig:block-evals}
\end{figure}

\paragraph{Anytime reading with the frozen decoder.}
After a prefix of stage~3 we skip the rest of the stage and classify with the model's
own trained downsample, stage~4 and head (\cref{fig:prefix-acc,fig:block-evals}; full
validation).
No probe is trained~\citep{alain2016probes,belrose2023tuned}, so the score measures how
close each prefix is to the state the decoder expects.
On native prefixes, top-1 at $t{=}3$ is $\prefixTiedThree\%$ for the tied stage against
$\prefixUntiedThree\%$ for the untied one; at $t{=}5$ it is $\prefixTiedFive\%$ against
$\prefixUntiedFive\%$.
Refining the path at $R{=}20$ moves the same curves only slightly
($\prefixTiedThreeR\%$ and $\prefixUntiedThreeR\%$ at $t{=}3$).
The decoder was trained on $x_T$, so a low score does not mean that early features lack
information; it means that the tied state enters the decoder's operating region earlier,
as the alignment and $t_{50}$ of \cref{sec:nine-directions} suggest.
Alignment and $t_{50}$ are consistent with this mechanism; they do not prove it
causally.
The frozen decoder is the right measure of early exit without training extra heads: the
tied stage is anytime with its own downstream network.

\Cref{fig:block-evals} puts the same prefixes on a compute axis against other ways of
spending few block evaluations at horizon $T{=}9$.
At three evaluations the tied prefix already reaches $\prefixTiedThree\%$, while the
equispaced untied triple $\{0,4,8\}$ with $\Delta t{=}3$ reaches only
$\untiedBlocksZeroFourEight\%$ and the best two-block pair we tested reaches $57.2\%$
(\cref{app:block-ops}).
Equispaced untied subsets climb toward the native score as $L$ grows (e.g.\
$\eqLFour\%$ at $L{=}4$, $\eqLSix\%$ at $L{=}6$, $\eqLEight\%$ at $L{=}8$), but they
stay below the tied prefix until late in the stage.
Coarse Euler on the tied field at the same $T$ is worse still at small step counts
($\eulerTiedThree\%$ with three steps of size $3$), so enlarging $\Delta t$ is not a
substitute for the anytime prefixes.

\paragraph{What it costs.}
Sharing costs $\accGapTied$ points with $\paramsTiedFracFewer\%$ fewer parameters
(\cref{sec:weight_tied}).
Tripling the applications of the shared block, at the same parameter count, reaches
only $\accTiedDTwentySeven\%$ and recovers none of the gap
($\accRecoveryDTwentySeven$ points relative to the $9$-step tied stage).
A reading, as a hypothesis rather than a fact: the gap is not bought by depth but by
having distinct fields; it is the price of autonomy, because a single field cannot
depend on $t$.
The gap is larger than the spread of either pair of runs ($\accGapTiedLow$ to
$\accGapTiedHigh$ points over the four untied and tied pairings).
That reading connects to the conjecture that the massive channel acts as an implicit
clock inside an autonomous ODE (\cref{app:massive-activations}).
A natural test, not yet run, is a shared block conditioned on $t$: if the gap closes,
the missing ingredient was non-autonomy rather than capacity.

\section{Discussion}
\label{sec:discussion}

\Cref{tab:headline} collects the measurements that carry our reading.
The same residual algebra $x+f(x)$ supports two different transports, and refinement
at fixed horizon makes the difference visible without retraining either model.

\begin{table}[t]
    \centering
    \caption{Headline measurements on ImageNet-1k.
    Top-1: mean over the two runs of each model we train (one recipe).
    Gap: $R{=}1$ to the ODE limit (\cref{tab:r-ablation}); straightness (Str.) and
    consecutive block cosine at $R{=}1$ for the untied families and at $R{=}100$ for the
    tied stage, two dominant channels removed (\cref{tab:coherence,app:arch-transport}).
    For our ConvNeXt-T models, entries are first run / second run (\cref{app:seeds}).
    Tied, $27$ apps.: same parameters as Tied, trained at $T{=}27$.
    Swin-T and the ResNets are torchvision checkpoints that we did not retrain.}
    \label{tab:headline}
    \small
    \setlength{\tabcolsep}{2.2pt}
    \resizebox{\linewidth}{!}{%
    \begin{tabular}{lrrrrr}
        \toprule
        Model & Params & Top-1 & Gap & Str. & $\cos_{k,k+1}$ \\
        \midrule
        ConvNeXt-T         & \paramsUntied M & \accUntied & $-\gapUntiedODE$\,/\,$-\gapUntiedODESOne$ & \strUntied\,/\,0.48 & \cosUntied\,/\,0.16 \\
        Weight-tied S3     & \paramsTied M & \accTied & $-\gapTiedODE$\,/\,$-\gapTiedODESOne$ & \strTied\,/\,0.77 & \cosTied\,/\,0.92 \\
        Tied, $27$ apps.   & \paramsTied M & \accTiedDTwentySeven & -- & -- & -- \\
        All-stages tied    & \paramsAllTied M  & \accAllTied & -- & -- & -- \\
        Swin-T             & --     & \accSwin & $-\gapSwinODE$ & 0.80 & 0.43 \\
        ResNet-50          & --     & \accRFifty & $-\gapRFiftyODE$ & 0.37 & $-0.11$ \\
        ResNet-101         & --     & \accROneOhOne & $-\gapROneOhOneODE$ & 0.16 & 0.01 \\
        \bottomrule
    \end{tabular}%
    }
\end{table}

\paragraph{What does one field lose against nine?}
We now have a partial answer.
One shared block keeps all but $\accGapTied$ points of nine with a third fewer
parameters, reaches the decoder's operating region earlier
(\cref{sec:buys-costs}), and extra depth with the same field recovers none of the
gap (\cref{sec:weight_tied}).
A hypothesis, not a tested claim: what the untied stage buys is the freedom for the
field to depend on depth, not more applications of one map.
A shared block conditioned on $t$ would test that reading.
We do not claim that the untied directions are unnecessary, nor that the blocks compute
functions simpler than their parameter counts allow; that remains an untested
hypothesis for future work.

\paragraph{Refinement as a probe beyond ConvNeXt.}
Every architecture converges to a continuous limit at fixed $T$ that keeps the function
within $\gapTiedODE$ to $\gapUntiedODE$ points, although it sits
$\angleTiedRefine^\circ$ to $\angleUntiedRefine^\circ$ from the native state
(\cref{app:solver-endpoints}); breaking the horizon instead collapses every network.
A trained stage is a sequence of one-step solves, each replaceable by a finer integral
of the same block, but not a Neural ODE with weights smooth in depth
(\cref{app:bilinear}).
The probe needs no retraining, the Gram statistics only need block increments and
prefix decoding only needs the trained downstream network, so all three can be applied
unchanged to other residual streams; we leave transformers outside vision to future
work (\cref{sec:conclusion}).

\paragraph{Toward mostly autonomous fields.}
The two regimes suggest a design space between them: a shared field with small
per-block corrections, or cycles of a few shared blocks, would interpolate between an
autonomous and a switched flow.
Related schemes exist for convolutional networks~\citep{savarese2019learning} and
transformers, through cyclic layer sharing~\citep{takase2021lessons} and shared layers
with low-rank updates~\citep{bae2024relaxed}.
Designing fields that are mostly autonomous with controlled non-autonomy is future
work; the coherence statistics place such models on the ladder from random to
autonomous and can test whether coherence and accuracy move together.

\paragraph{Limitations.}
All results are on ImageNet-1k classification.
The weight-tied and untied ConvNeXt-T have two runs each under one recipe, so the
accuracy gap has only a coarse estimate of its spread; the $27$-application and
all-stages tied runs are single runs.
The probes use one checkpoint per model; the transport statistics of the second pair
are reported in \cref{app:seeds}.
We describe how the two transports differ and give a partial account of the cost; we
do not claim a causal explanation of the $\accGapTied$-point gap.
The channel basis is not privileged, so per-coordinate readings of the trajectories
are partly determined by the Gram matrix and partly by the basis
(\cref{app:per-coordinate}); we base our claims on Gram statistics only.
The metrics exclude the massive ConvNeXt channel and the Swin corner tokens, and we
have not tested whether the ReLU after the ResNet sum explains its negatively
correlated increments (\cref{app:arch-transport}).
The frozen decoder measures readiness for the trained head, not information content.

\section{Conclusion}
\label{sec:conclusion}

Refining residual stages at a fixed horizon is a training-free probe: on ConvNeXt,
Swin and ResNet the continuous limit costs less than \refineLossBound{} top-1 point,
whereas changing the horizon collapses every network, and the refined path stays
faithful to the native Gram geometry.
A trained stage is a switched composition of one ODE per block, not one ODE with
weights smooth in depth.
In ConvNeXt-T the nine blocks write nearly orthogonal, positively correlated
directions that later blocks essentially never reverse, with straightness $\strUntied$ and turns of
about $\turnMean^\circ$ at every boundary.
Weight tying turns the same stage into one autonomous, anytime flow that a frozen
decoder reads much earlier, at a cost of $\accGapTied$ points that extra depth does
not buy.
The open design question is how to keep most of that autonomy while allowing a
controlled dependence on depth.

\paragraph{Future work.}
This study is focused on vision, and its transport analysis on stage~3.
Refined at a fixed horizon, every network we tested converges to a continuous limit, and,
more to the point, that limit does not collapse accuracy.
Whether both properties hold in the other stages, and in transformer language models
and large language models, remains to be tested.
There, the same probe and transport statistics would follow how token representations
evolve from layer to layer.
Looped transformers~\citep{dehghani2019universal,giannou2023looped}, which apply one
block repeatedly as our weight-tied stage does, are the closest analogue and the
natural first test.

\bibliography{paper}
\bibliographystyle{icml2026}

\newpage
\appendix

\section{Training recipe}
\label{app:training}

We train on ImageNet-1k~\citep{deng2009imagenet} at $224{\times}224$.
\Cref{tab:app-training} lists the full hyper-parameter table, next to the official
ConvNeXt-T recipe~\citep{liu2022convnext}.
The models we train from scratch share the same augmentation, regularisation,
optimiser and learning-rate schedule; they differ only in stage-3 depth and weight
sharing, as marked in the table.
The official ConvNeXt-T uses batch size $4096$ and base learning rate $4{\times}10^{-3}$.
Linear scaling to our batch of $1024$ gives $1{\times}10^{-3}$, which is the peak we use
for every model.
We use a $10$-epoch warmup instead of the official $20$.
The untied and tied ConvNeXt-T are each trained twice.
Both untied runs (seeds $0$ and $1$) and the second tied run (seed $1$) use two
processes of $256$ images with two gradient-accumulation steps; the first tied run,
the $D{=}27$ and the all-stages runs use four distributed processes of $256$ images
without a fixed seed.
Mixup and CutMix are drawn per process batch of $256$ in both set-ups.
The two tied runs, one per set-up, reach $\accTiedSZero$ and $\accTiedSOne\%$, so the
parallel layout does not move accuracy beyond run-to-run noise.

An earlier untied run used half of that peak ($5{\times}10^{-4}$) with the official
$20$-epoch warmup, a minimum learning rate of $10^{-6}$ and one process with
\texttt{DataParallel}; it reached $\accUntiedLegacy\%$, $0.8$ points below the matched
runs, so the untied model is sensitive to the peak learning rate while the official
peak transfers.

Weight decay is applied only to convolution and linear weights (tensors of rank
$\ge 2$).
LayerNorm gain and bias, convolution/linear bias and LayerScale $\gamma$ are decay-free,
following the ConvNeXt / DeiT convention.
Convolution and linear weights are initialised with truncated normal $\mathcal{N}(0,0.02^2)$;
LayerScale uses $\gamma{=}10^{-6}$.
There is no layer-wise learning-rate decay, no gradient clipping, no mixed precision and
no exponential moving average of the weights.
The learning-rate schedule is a linear warmup (starting at $10^{-6}$) followed by cosine
decay to the listed minimum, advanced once per optimiser step.

\begin{table*}[t]
    \centering
    \caption{ImageNet-1k training settings.
    Official ConvNeXt-T from~\citet{liu2022convnext}; the remaining columns are the
    models we train.
    CNX-T: untied baseline.
    Tied: stage~3 shares one block ($9$ applications, $T{=}9$, $\Delta t{=}1$).
    $D{=}27$: same shared block applied $27$ times, trained from scratch at $T{=}27$,
    $\Delta t{=}1$ (same parameter count as Tied).
    All: one shared block per stage.
    Processes $\times$ batch $\times$ gradient-accumulation steps; the two Tied entries
    are its two runs.}
    \label{tab:app-training}
    \small
    \setlength{\tabcolsep}{2.6pt}
    \begin{tabular}{lccccc}
        \toprule
        & Official & CNX-T & Tied & $D{=}27$ & All \\
        \midrule
        training epochs            & 300 & 300 & 300 & 300 & 300 \\
        warmup epochs              & 20 & 10 & 10 & 10 & 10 \\
        optimizer                  & AdamW & AdamW & AdamW & AdamW & AdamW \\
        base learning rate         & $4{\times}10^{-3}$ & $1{\times}10^{-3}$ & $1{\times}10^{-3}$ & $1{\times}10^{-3}$ & $1{\times}10^{-3}$ \\
        min.\ learning rate        & -- & $10^{-7}$ & $10^{-7}$ & $10^{-7}$ & $10^{-7}$ \\
        weight decay               & $0.05$ & $0.05$ & $0.05$ & $0.05$ & $0.05$ \\
        optimizer momentum         & $\beta{=}(0.9,0.999)$ & $\beta{=}(0.9,0.999)$ & $\beta{=}(0.9,0.999)$ & $\beta{=}(0.9,0.999)$ & $\beta{=}(0.9,0.999)$ \\
        batch size                 & $4096$ & $1024$ & $1024$ & $1024$ & $1024$ \\
        processes $\times$ batch   & -- & $2{\times}256{\times}2$ & $4{\times}256$ / $2{\times}256{\times}2$ & $4{\times}256$ & $4{\times}256$ \\
        runs                       & -- & $2$ & $2$ & $1$ & $1$ \\
        stage-3 applications       & $9$ & $9$ & $9$ & $27$ & $9$ \\
        trained horizon $T$        & $9$ & $9$ & $9$ & $27$ & $9$ \\
        random seed                & -- & $0$, $1$ & none, $1$ & none & none \\
        learning rate schedule     & cosine & cosine & cosine & cosine & cosine \\
        warmup schedule            & linear & linear & linear & linear & linear \\
        layer-wise lr decay        & None & None & None & None & None \\
        RandAugment                & $(9,0.5)$ & $(9,0.5)$ & $(9,0.5)$ & $(9,0.5)$ & $(9,0.5)$ \\
        Mixup $\alpha$             & $0.8$ & $0.8$ & $0.8$ & $0.8$ & $0.8$ \\
        CutMix $\alpha$            & $1.0$ & $1.0$ & $1.0$ & $1.0$ & $1.0$ \\
        random erasing             & $0.25$ & $0.25$ & $0.25$ & $0.25$ & $0.25$ \\
        color jitter               & $0.4$ & $0.4$ & $0.4$ & $0.4$ & $0.4$ \\
        label smoothing            & $0.1$ & $0.1$ & $0.1$ & $0.1$ & $0.1$ \\
        stochastic depth           & $0.1$ & $0.1$ & $0.1$ & $0.1$ & $0.1$ \\
        LayerScale init            & $10^{-6}$ & $10^{-6}$ & $10^{-6}$ & $10^{-6}$ & $10^{-6}$ \\
        gradient clip              & None & None & None & None & None \\
        exp.\ moving average       & None & None & None & None & None \\
        mixed precision            & -- & off & off & off & off \\
        \bottomrule
    \end{tabular}
\end{table*}

Mixup and CutMix are applied to every training batch (switch probability $0.5$), and the
loss is soft-target cross-entropy on the mixed labels.
Per-image augmentation is the timm ConvNeXt stack: random resized crop, horizontal flip,
RandAugment \texttt{rand-m9-mstd0.5}, color jitter $0.4$ and random erasing
(probability $0.25$, pixel mode).
Validation uses the standard centre crop.
Stochastic depth, when enabled, is ramped linearly from $0$ to the listed peak across the
$18$ residual blocks of the untied model.
In the weight-tied model it is applied per application of the shared block: the $k$-th
application in stage~3 uses the rate of the $k$-th untied stage-3 block,
$\mathrm{linspace}(0,0.1,18)[6{+}k]$, i.e.\ $0.035$ to $0.082$, so both models drop the
same expected fraction of stage-3 updates.
For the $D{=}27$ run the same per-application schedule is extended over the $27$
applications (\texttt{scripts/train\_shared\_convnext\_D27.py}).

\section{Second runs, dominant channels and a late channel}
\label{app:seeds}

The main text analyses one checkpoint per model, the first untied run and the first tied
run, with the two dominant stage-3 channels removed from every geometric statistic
(\cref{sec:massive_activations}).
This appendix repeats the measurements on the second runs (\cref{app:training}),
compares removing one or two channels, and describes the channel that motivates the
second removal.

\begin{figure}[t]
    \centering
    \includegraphics[width=\linewidth]{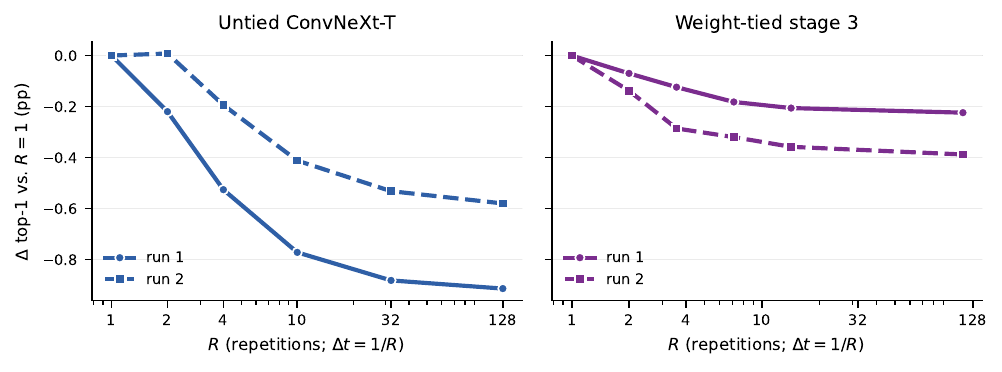}
    \caption{Change of top-1 from the native network under Euler refinement at fixed
    horizon, both runs of each model (full validation).
    Weight-tied: $9R$ applications of the shared block.}
    \label{fig:app-seed-refinement}
\end{figure}

\paragraph{Second runs.}
\Cref{tab:app-seeds} lists the headline statistics of both runs of each model.
The second runs reproduce every qualitative reading of the main text: the untied stage
writes nearly orthogonal, positively correlated increments (consecutive cosine $0.13$
and $0.16$) that later blocks essentially never reverse ($E{<}0.001$), sits between
the random and the tied straightness, crosses half of its displacement late
($t_{50}{\approx}7.3$--$7.4$ against $4.2$), turns by about $80^\circ$ at every block
boundary and is read by the frozen decoder much later than the tied stage.
The refinement curves (\cref{fig:app-seed-refinement}) have the same shape in both
runs, but the size of the gap to the ODE limit varies between runs ($0.92$ and $0.59$
points untied, $0.22$ and $0.39$ tied); in both pairs the untied stage loses more.

\begin{table}[t]
    \centering
    \caption{Both runs of each model (two dominant channels removed; $500$ images).
    Gap: $R{=}1$ to the ODE limit (full validation).
    Min.\ $s_k$ and align at $R{=}100$; prefixes: native frozen-decoder top-1 at
    $t{=}3$ and $t{=}5$ (full validation).}
    \label{tab:app-seeds}
    \small
    \setlength{\tabcolsep}{3pt}
    \resizebox{\linewidth}{!}{%
    \begin{tabular}{lrrrr}
        \toprule
        & \multicolumn{2}{c}{Untied} & \multicolumn{2}{c}{Tied} \\
        \cmidrule(lr){2-3}\cmidrule(lr){4-5}
        & run 1 & run 2 & run 1 & run 2 \\
        \midrule
        top-1                     & 81.91 & 81.60 & 80.34 & 80.38 \\
        gap to ODE limit          & $-0.92$ & $-0.59$ & $-0.22$ & $-0.39$ \\
        Str.\ $R{=}1$             & 0.471 & 0.478 & 0.705 & 0.701 \\
        Str.\ $R{=}100$           & 0.463 & 0.481 & 0.768 & 0.767 \\
        $\cos_{k,k+1}$, $R{=}1$   & 0.133 & 0.164 & 0.761 & 0.753 \\
        $E$, $R{=}1$              & 0.000 & 0.000 & 0.000 & 0.000 \\
        min.\ $s_k$               & 0.01 & $-0.14$ & 0.84 & 0.84 \\
        align                     & 0.377 & 0.382 & 0.747 & 0.752 \\
        $t_{50}$                  & 7.34 & 7.39 & 4.15 & 4.24 \\
        boundary turn ($^\circ$)  & 82 & 80 & -- & -- \\
        prefix $t{=}3$ / $t{=}5$  & 32.5 / 70.2 & 35.1 / 70.7 & 72.2 / 78.9 & 72.5 / 79.0 \\
        \bottomrule
    \end{tabular}%
    }
\end{table}

\paragraph{One or two removed channels.}
\Cref{tab:app-topk} compares removing only the massive channel ($k{=}1$) with removing
the two largest channels ($k{=}2$, the main-text protocol).
On the earlier untied run, the second untied run and both tied runs, the two choices
agree to within about $0.01$ in straightness and cosine.
Only the first untied run changes: with $k{=}1$ its straightness drops from $0.517$ at
$R{=}1$ to $0.480$ at $R{=}100$, the within-block factor falls to $C/L{=}0.954$, a few
image and block pairs show reversal ($1.2\%$ with $s_k{<}0$, $\min s_k{=}{-0.85}$,
$E{=}0.002$) and $t_{50}$ moves to $8.05$; with $k{=}2$ it behaves like the other
untied runs.
The same channel inflates the native-to-limit distance of the stage-3 endpoint
($38^\circ$ with $k{=}1$, $24^\circ$ with $k{=}2$, $N{=}32$) and the mean relative step
($\rho{=}0.62$ against $0.54$), which is why the matched random gain is $g^\ast{=}1.35$
for every model under the main-text protocol.

\begin{table}[t]
    \centering
    \caption{Transport statistics with the massive channel removed ($k{=}1$) or the two
    largest channels removed ($k{=}2$). Str.: $R{=}1$ / $R{=}100$; $\cos_{k,k+1}$ and $E$
    at $R{=}1$; $t_{50}$ at $R{=}100$.}
    \label{tab:app-topk}
    \small
    \setlength{\tabcolsep}{2.4pt}
    \resizebox{\linewidth}{!}{%
    \begin{tabular}{lcrrrr}
        \toprule
        Model & $k$ & Str. & $\cos_{k,k+1}$ & $E$ & $t_{50}$ \\
        \midrule
        Untied, $5{\times}10^{-4}$ & 1 & 0.501 / 0.502 & 0.165 & 0.000 & 7.45 \\
                                   & 2 & 0.499 / 0.500 & 0.162 & 0.000 & 7.47 \\
        Untied, run 1              & 1 & 0.517 / 0.480 & 0.122 & 0.002 & 8.05 \\
                                   & 2 & 0.471 / 0.463 & 0.133 & 0.000 & 7.34 \\
        Untied, run 2              & 1 & 0.487 / 0.485 & 0.159 & 0.000 & 7.71 \\
                                   & 2 & 0.478 / 0.481 & 0.164 & 0.000 & 7.39 \\
        Tied, run 1                & 1 & 0.718 / 0.779 & 0.768 & 0.000 & 4.19 \\
                                   & 2 & 0.705 / 0.768 & 0.761 & 0.000 & 4.15 \\
        Tied, run 2                & 1 & 0.710 / 0.773 & 0.758 & 0.000 & 4.24 \\
                                   & 2 & 0.701 / 0.767 & 0.753 & 0.000 & 4.24 \\
        \bottomrule
    \end{tabular}%
    }
\end{table}

\begin{figure*}[t]
    \centering
    \includegraphics[width=\textwidth]{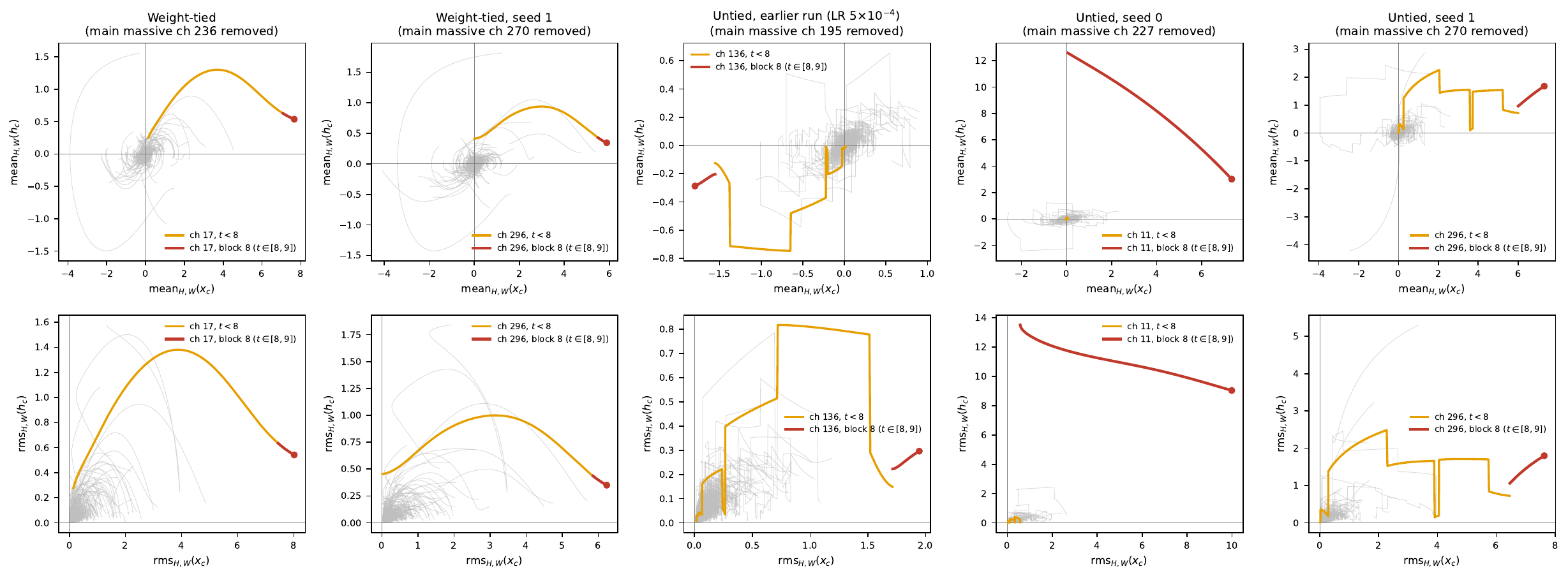}
    \caption{Phase portraits of the stage-3 channels without the massive one ($R{=}100$,
    mean over $500$ images of the spatial mean (top) or spatial RMS (bottom) of the
    image-averaged state).
    Each grey line is one channel; the largest remaining channel at $t{=}9$ is
    highlighted, red over the last block ($t\in[8,9]$).
    Only the first untied run has a channel written by the last block (channel~$11$);
    image averaging understates it by about $2.5\times$.}
    \label{fig:app-late-channel}
\end{figure*}

\paragraph{A channel written by the last block.}
In the first untied run the second-largest stage-3 channel, channel~$11$, is at noise
level until $t{=}8$ ($3$ times the median channel norm of the image-averaged state) and
reaches $47$ times the median at $t{=}9$: the last block writes it from zero, entering
with a large velocity that it brakes as the value grows (\cref{fig:app-late-channel}).
Per image it is larger still: with the massive channel removed it holds $47\%$ of
$\|x_T\|^2$ and $77\%$ of the energy of the last block's increment, and $53\%$ of the
stage-3 exit energy.
Yet the network does not use it: replacing it by zero or by its mean at the stage-3 exit
changes top-1 by $0.03$ and $0.06$ points, as a random channel does
(\cref{tab:app-exit-ablation}).
No other model shows such a channel.
In the tied runs and in the earlier untied run the second channel grows gradually or
in steps and keeps its size over the last block, and in the second untied run it is
already at $40$ times the median at $t{=}8$.
A large, input-dependent direction that the decoder ignores would dominate any
Euclidean statistic of the state without saying anything about the computation, which is
why the main-text protocol removes the two largest channels in every model.

\section{Full Midpoint and RK4 refinement tables}
\label{app:solvers}

We use the same $R$ (repetitions) as in the main text: $\Delta t{=}1/R$ so that
$T{=}n$ is conserved ($n{=}9$ for ConvNeXt stage~3).
Tables~\ref{tab:app-cnx}--\ref{tab:app-r101} report the piecewise-constant schedule for Euler (RK1),
Midpoint (RK2) and RK4 on each pretrained model.
\Cref{tab:app-shared-t9} gives the same solvers for the weight-tied ConvNeXt-T at
fixed horizon $T{=}9$ ($9R$ applications of the shared block).
In every case the three integrators converge to the same continuous limit once the
step is fine enough; at $R{=}1$, RK4 already sits within $0.1$ points of that limit on
every model, and Midpoint does on ConvNeXt but not on the ResNets.
The ConvNeXt-T column is the evaluation of the final checkpoint; repeated evaluations
of the same checkpoint differ by up to two images ($0.004$ points) because of
nondeterministic GPU kernels.

\begin{table}[t]
    \centering
    \caption{ConvNeXt-T (first run), piecewise-constant schedule, top-1 (\%).}
    \label{tab:app-cnx}
    \setlength{\tabcolsep}{4pt}
    \begin{tabular}{lrrr}
        \toprule
        $R$ & Euler & Mid & RK4 \\
        \midrule
        1   & 81.91 & 80.92 & 80.91 \\
        2   & 81.69 & 80.97 & 80.99 \\
        4   & 81.39 & 80.98 & 80.99 \\
        10  & 81.14 & 80.98 & 80.99 \\
        32  & 81.03 & 80.99 & 80.99 \\
        128 & 81.00 & 80.99 & 80.99 \\
        \bottomrule
    \end{tabular}
\end{table}

\begin{table}[t]
    \centering
    \caption{Swin-T, piecewise-constant schedule, top-1 (\%).}
    \label{tab:app-swin}
    \setlength{\tabcolsep}{4pt}
    \begin{tabular}{lrrr}
        \toprule
        $R$ & Euler & Mid & RK4 \\
        \midrule
        1   & 81.08 & 80.29 & 80.33 \\
        2   & 80.90 & 80.34 & 80.31 \\
        4   & 80.65 & 80.33 & 80.32 \\
        10  & 80.47 & 80.32 & 80.31 \\
        32  & 80.38 & 80.32 & 80.32 \\
        128 & 80.34 & 80.31 & 80.32 \\
        \bottomrule
    \end{tabular}
\end{table}

\begin{table}[t]
    \centering
    \caption{ResNet-50, piecewise-constant schedule, top-1 (\%).}
    \label{tab:app-r50}
    \setlength{\tabcolsep}{4pt}
    \begin{tabular}{lrrr}
        \toprule
        $R$ & Euler & Mid & RK4 \\
        \midrule
        1   & 80.34 & 78.94 & 79.42 \\
        2   & 80.06 & 79.41 & 79.43 \\
        4   & 79.84 & 79.44 & 79.43 \\
        10  & 79.61 & 79.44 & 79.43 \\
        32  & 79.50 & 79.43 & 79.44 \\
        128 & 79.45 & 79.43 & 79.43 \\
        \bottomrule
    \end{tabular}
\end{table}

\begin{table}[t]
    \centering
    \caption{ResNet-101, piecewise-constant schedule, top-1 (\%).}
    \label{tab:app-r101}
    \setlength{\tabcolsep}{4pt}
    \begin{tabular}{lrrr}
        \toprule
        $R$ & Euler & Mid & RK4 \\
        \midrule
        1   & 81.67 & 80.95 & 81.06 \\
        2   & 81.58 & 81.07 & 81.04 \\
        4   & 81.38 & 81.06 & 81.05 \\
        10  & 81.22 & 81.05 & 81.05 \\
        32  & 81.12 & 81.05 & 81.04 \\
        128 & 81.06 & 81.04 & 81.05 \\
        \bottomrule
    \end{tabular}
\end{table}

\begin{table}[t]
    \centering
    \caption{Shared ConvNeXt-T, fixed $T{=}9$ ($\Delta t{=}1/R$; $9R$ shared steps), top-1 (\%).}
    \label{tab:app-shared-t9}
    \setlength{\tabcolsep}{3.5pt}
    \small
    \begin{tabular}{lrrrrr}
        \toprule
        $R$ & Steps & $\Delta t$ & Euler & Mid & RK4 \\
        \midrule
        $1/9$   & 1     & 9      & 47.06 & 0.61  & 2.70 \\
        $2/9$   & 2     & 4.5    & 5.85  & 10.42 & 47.98 \\
        $3/9$   & 3     & 3      & 37.45 & 54.47 & 71.37 \\
        $4/9$   & 4     & 2.25   & 67.83 & 73.57 & 78.90 \\
        $5/9$   & 5     & 1.8    & 77.23 & 78.70 & 79.97 \\
        $6/9$   & 6     & 1.5    & 79.48 & 79.85 & 80.10 \\
        $7/9$   & 7     & 1.29   & 80.19 & 80.12 & 80.11 \\
        $8/9$   & 8     & 1.13   & 80.38 & 80.21 & 80.11 \\
        $1$     & 9     & 1      & 80.34 & 80.19 & 80.11 \\
        $4/3$   & 12    & 0.75   & 80.35 & 80.14 & 80.12 \\
        $2$     & 18    & 0.5    & 80.27 & 80.12 & 80.12 \\
        $32/9$  & 32    & 0.28   & 80.22 & 80.11 & 80.12 \\
        $128/9$ & 128   & 0.07   & 80.14 & 80.12 & 80.12 \\
        $1024/9$& 1024  & 0.009  & 80.12 & 80.12 & 80.12 \\
        $10000/9$&10000 & 0.0009 & 80.12 & --    & -- \\
        \bottomrule
    \end{tabular}
\end{table}

\begin{figure}[t]
    \centering
    \includegraphics[width=\linewidth]{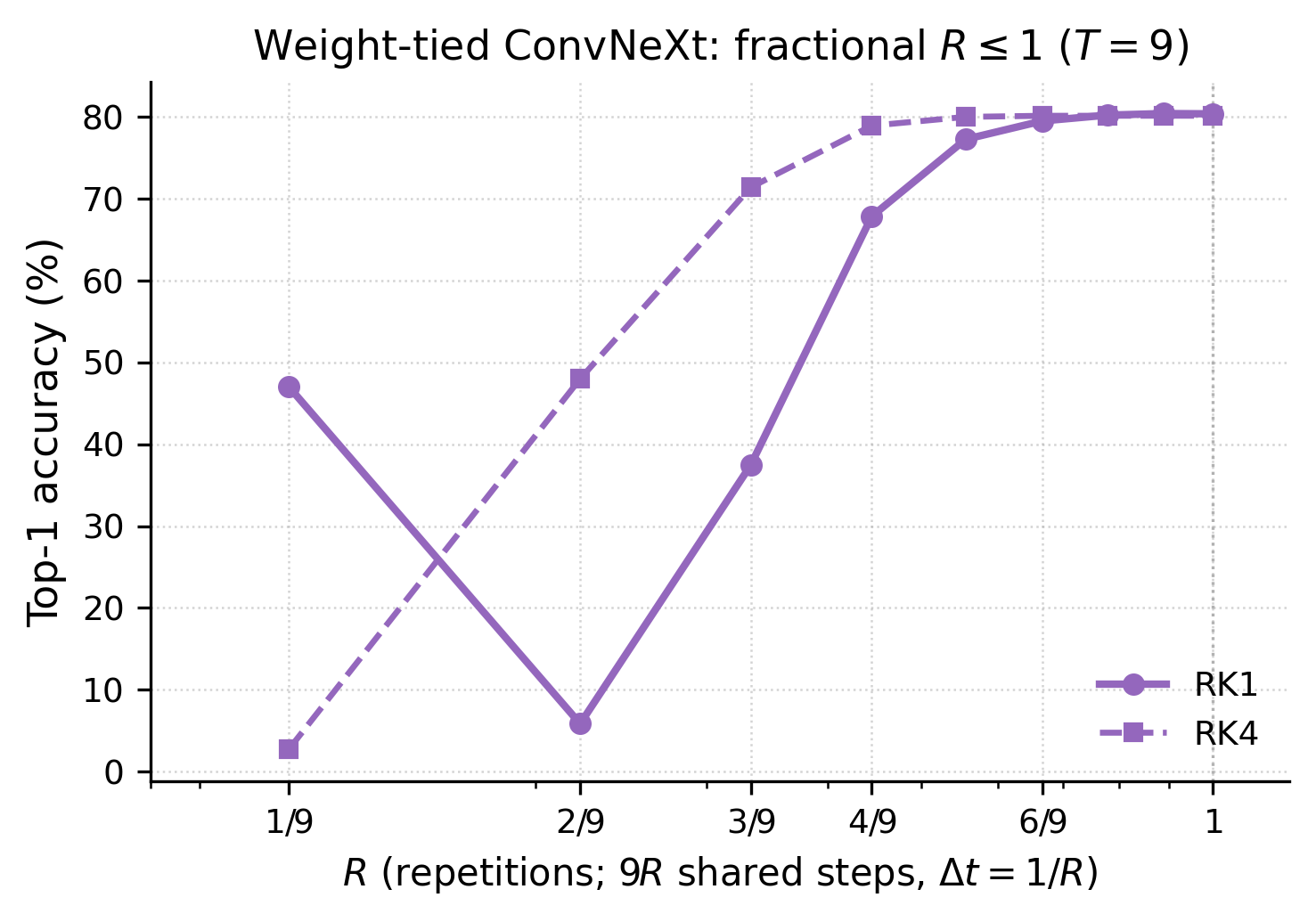}
    \caption{Weight-tied ConvNeXt-T at fixed $T{=}9$ with $9R\le 9$ steps
    (Euler solid, RK4 dashed).}
    \label{fig:shared-fractional}
\end{figure}

\begin{figure}[t]
    \centering
    \includegraphics[width=\linewidth]{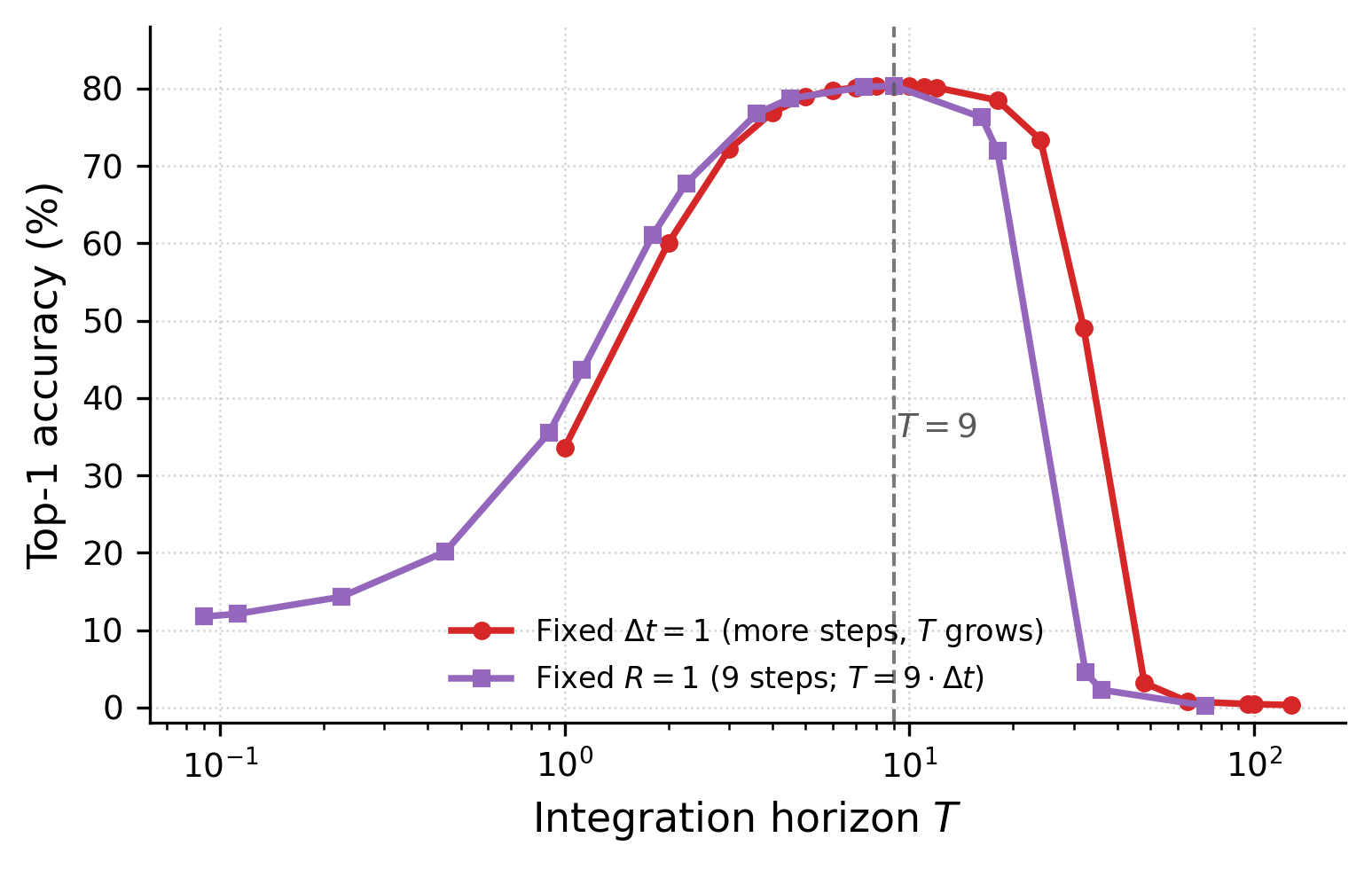}
    \caption{Weight-tied ConvNeXt-T: top-1 against horizon $T$.
    Red: fixed $\Delta t{=}1$ and more steps.
    Purple: nine steps with varying $\Delta t$ ($T{=}9\,\Delta t$).
    Both peak at the trained horizon $T{=}9$.}
    \label{fig:horizon}
\end{figure}

\paragraph{Large steps and the trained horizon.}
\Cref{fig:shared-fractional} plots the fractional rows of \cref{tab:app-shared-t9}.
Those coarse steps evidence the trained horizon; they are not a general compute
advantage of the tied stage.
With three Euler steps of size $3$ the tied model reaches only $37.5\%$, below the
$\untiedBlocksZeroFourEight\%$ of the untied blocks $0,4,8$ with the same $\Delta t{=}3$
(\cref{app:block-ops}), so saving evaluations by enlarging $\Delta t$ at fixed $T$
favours neither model in a simple way.
Euler is not monotone in the number of steps: one step of $\Delta t{=}9$ keeps
$47.1\%$, two steps of $4.5$ fall to $5.9\%$ and three steps of $3$ recover $37.5\%$.
The two-step path overshoots.
On $500$ images, the stage-3 exit norm without the massive channel is $1370$ after two
steps, three times the native $458$, against $452$ after one step and $683$ after
three; the single step lands at a normal norm in a different direction (cosine $0.41$
to the native exit), which the decoder still partly classifies.
Varying the number of unit steps at $\Delta t{=}1$, or $\Delta t$ at nine steps,
peaks at $T{=}9$ in both cases (\cref{fig:horizon}).
Script for the overshoot measurements: \texttt{scripts/undo\_geometry\_audit.py}.

\section{Solver agreement at the stage-3 endpoint}
\label{app:solver-endpoints}

\Cref{sec:usable-limit} asks whether a fine Euler step recovers the native
$R{=}1$ state.
A related question is whether two fine discretisations of the \emph{same} residual
field agree with each other, that is, whether a continuous limit exists at all.
\Cref{tab:app-solver-endpoints} compares stage-3 endpoints $x_T$ on the same
$N{=}32$ ImageNet validation images (one per random class, seed~$0$), after removing
the two dominant channels, as in the main-text metrics.
Relative distance is $\|x_a-x_b\|/\|x_b\|$; cosine is $\cos(x_a,x_b)$.

\begin{table}[t]
    \centering
    \caption{Pairwise stage-3 endpoint agreement (mean over $N{=}32$; two dominant
    channels removed; first runs). Horizon $T{=}9$ in every row.}
    \label{tab:app-solver-endpoints}
    \small
    \setlength{\tabcolsep}{3pt}
    \begin{tabular}{lrrr}
        \toprule
        Pair ($a$ vs.\ $b$) & rel.\ $\ell_2$ & $\cos$ & angle \\
        \midrule
        \multicolumn{4}{l}{\emph{ConvNeXt-T}} \\
        Euler $R{=}100$ vs.\ RK4 $R{=}100$ & $0.006$ & $1.000$ & $0.33^\circ$ \\
        Euler $R{=}100$ vs.\ Euler $R{=}200$ & $0.003$ & $1.000$ & $0.16^\circ$ \\
        Euler $R{=}100$ vs.\ Euler $R{=}1$ & $0.41$ & $0.91$ & $24^\circ$ \\
        RK4 $R{=}1$ vs.\ RK4 $R{=}100$ & $0.085$ & $0.995$ & $4.8^\circ$ \\
        \midrule
        \multicolumn{4}{l}{\emph{Weight-tied ConvNeXt-T ($9R$ shared steps)}} \\
        Euler $R{=}100$ vs.\ RK4 $R{=}100$ & $0.002$ & $1.000$ & $0.10^\circ$ \\
        Euler $R{=}100$ vs.\ Euler $R{=}200$ & $0.001$ & $1.000$ & $0.05^\circ$ \\
        Euler $R{=}100$ vs.\ Euler $R{=}1$ & $0.20$ & $0.98$ & $11^\circ$ \\
        RK4 $R{=}1$ vs.\ RK4 $R{=}100$ & $0.003$ & $1.000$ & $0.17^\circ$ \\
        \bottomrule
    \end{tabular}
\end{table}

Euler and RK4 (and Euler $R{=}100$ vs.\ $R{=}200$) collapse onto the same $x_T$, while
both remain far from the trained one-step path.
RK4 with the nine unit steps of the native schedule comes within $4.8^\circ$ of that
limit ($0.17^\circ$ for the tied stage), against $24^\circ$ for the native Euler path.
RK4 at $R{=}1$ matches the limit in top-1 to within $0.1$ points (\cref{tab:app-cnx})
while its state is still $8\%$ away, a reminder that accuracy is a coarse probe of
$x_T$.

\begin{figure*}[t]
    \centering
    \includegraphics[width=\textwidth]{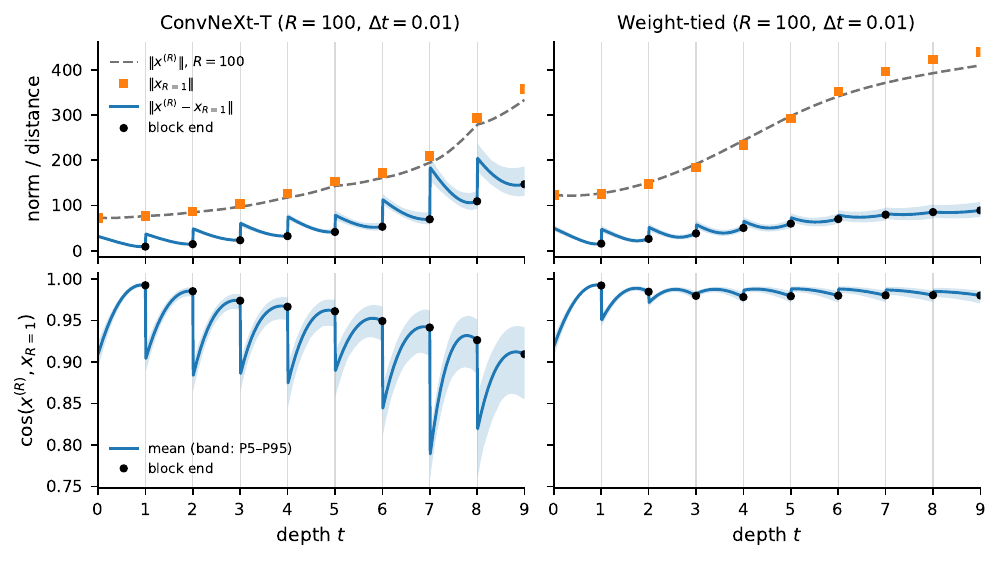}
    \caption{Refined ($R{=}100$) against native ($R{=}1$) stage-3 path for the untied
    (left) and weight-tied (right) ConvNeXt-T.
    \textbf{Top:} $\|x^{(R)}-x_{R{=}1}\|$ (solid) with both state norms for scale
    (dashed: refined; squares: native).
    \textbf{Bottom:} $\cos(x^{(R)},x_{R{=}1})$.
    Mean and P5--P95 over $500$ images; two dominant channels removed; dots mark the end of
    each native step.}
    \label{fig:dist-r1-compare}
\end{figure*}

\paragraph{Accumulated and bounded refinement error.}
\Cref{fig:dist-r1-compare} follows the gap between the refined ($R{=}100$) and the
native path along the whole stage, on the $500$ images of the main text.
After the first native step both models have cosine $0.99$ to the native path.
In the untied ConvNeXt-T the block-end cosine keeps falling, to $0.91$ at $t{=}9$
($24.6^\circ$), and the distance grows from $9.5$ to $147.2$: each block receives an
input that has already drifted.
In the weight-tied model the cosine settles at about $0.98$ after two or three steps
and stays there ($11.5^\circ$ at $t{=}9$).
Both refined paths end about $7\%$ shorter than the native ones ($333.3$ against
$357.2$ untied, $409.3$ against $439.4$ tied), so the larger relative gap of the untied
stage ($0.41$ against $0.20$) is mostly a rotation.

\section{Random-initialisation control for the continuous limit}
\label{app:random-init}

\Cref{app:solver-endpoints} shows that the trained stage~3 has a continuous limit.
That alone is weak evidence.
Every residual field we study (convolutions, linear layers, normalisation, GELU/ReLU,
softmax attention) is locally Lipschitz with at most linear growth (attention outputs
are convex combinations of the values), so the ODE $\dot x=f_i(x)$ has a unique solution
on $[0,T]$ and Euler converges to it at first order, whatever the
weights~\citep{hairer1993solving}.
We check this empirically on all five architectures and use random fields of
controlled strength as a reference scale for the trained ones.

\paragraph{Setup.}
Every convolution and linear layer is drawn with Xavier-normal
initialisation~\citep{glorot2010understanding} (gain~$1$, zero bias, seed~$0$);
normalisation layers keep their default parameters, and ConvNeXt LayerScale is set to
$\gamma{=}1$ (its default $10^{-6}$ makes $f\approx0$).
The stage-3 blocks are then re-drawn with Xavier gain $g\in\{0.25,0.5,1,2,4,8\}$, so the
stage-3 input is identical across gains and only the field strength changes.
For ResNet the field is $f_i(x)=\mathrm{block}_i(x)-x$, which includes the ReLU applied
after the addition, and the first stage-3 block, whose projection shortcut changes the
resolution and width, runs once without refinement, so $n{=}5$ for ResNet-50 and
$n{=}22$ for ResNet-101 (the same convention holds in every experiment); for Swin one block contains both residual sub-layers (attention and
MLP), as in the main text.
For each network we integrate stage~3 to $T{=}n$ and compare the endpoint $x_T$ of Euler
at $R\in\{1,10,100,1000\}$ and of RK4 at $R{=}1$ against RK4 at $R{=}100$, on the $N{=}32$
images of \cref{app:solver-endpoints}.
The field strength is summarised by the mean relative step of the native path,
\begin{equation}
    \rho \;=\; \frac{1}{n}\sum_{i=0}^{n-1}\frac{\|f_i(x_i)\|}{\|x_i\|},
    \qquad x_{i+1}=x_i+f_i(x_i),
    \label{eq:step-ratio}
\end{equation}
i.e.\ how far a single block moves the state relative to its size.
Because $\rho$ grows with $g$ at a different rate in each architecture (about $g^3$ for
ResNet, whose bottleneck has three unnormalised convolutions), we compare trained and random networks at
matched~$\rho$: for each architecture we add one gain $g^\star$ chosen so that $\rho$
matches the trained network.
Trained ConvNeXt rows zero the two dominant channels (\cref{sec:massive_activations});
ResNet and Swin have no channel of comparable dominance at stage~3 (zeroing the largest
one changes every entry by less than $0.6^\circ$), so all rows except those use all
channels.

\begin{table}[t]
    \centering
    \caption{Angle between $x_T$ and the RK4 $R{=}100$ reference ($T{=}n$, mean over
    $N{=}32$). $g$: Xavier gain of the stage-3 blocks; $\rho$: mean relative step
    \eqref{eq:step-ratio}; $^\star$: gain matched to the trained $\rho$.
    Trained ConvNeXt rows: first runs, two dominant channels removed.
    Rows sorted by $\rho$.}
    \label{tab:app-random-init}
    \small
    \setlength{\tabcolsep}{3pt}
    \begin{tabular}{lrrrrr}
        \toprule
        Init & $\rho$ & \multicolumn{3}{c}{Euler} & RK4 \\
        \cmidrule(lr){3-5}
             &        & $R{=}1$ & $R{=}10$ & $R{=}100$ & $R{=}1$ \\
        \midrule
        \multicolumn{6}{l}{\emph{ConvNeXt-T (nine blocks)}} \\
        $g{=}0.5$  & 0.13 & $1.5^\circ$  & $0.15^\circ$ & $0.02^\circ$ & $0.00^\circ$ \\
        $g{=}1$    & 0.41 & $15.8^\circ$ & $1.6^\circ$  & $0.16^\circ$ & $0.07^\circ$ \\
        \textbf{Trained} & \textbf{0.54} & $\mathbf{24.4^\circ}$ & $\mathbf{3.3^\circ}$ & $\mathbf{0.33^\circ}$ & $\mathbf{4.8^\circ}$ \\
        $g^\star{=}1.35$ & 0.56 & $30.2^\circ$ & $3.4^\circ$ & $0.34^\circ$ & $0.92^\circ$ \\
        $g{=}2$    & 0.77 & $47.0^\circ$ & $6.7^\circ$  & $0.69^\circ$ & $8.4^\circ$ \\
        \midrule
        \multicolumn{6}{l}{\emph{Weight-tied ConvNeXt-T (one block)}} \\
        $g{=}0.5$  & 0.12 & $2.7^\circ$  & $0.27^\circ$ & $0.03^\circ$ & $0.00^\circ$ \\
        $g^\star{=}1$ & 0.30 & $11.9^\circ$ & $1.3^\circ$ & $0.13^\circ$ & $0.05^\circ$ \\
        \textbf{Trained} & \textbf{0.31} & $\mathbf{11.3^\circ}$ & $\mathbf{1.0^\circ}$ & $\mathbf{0.10^\circ}$ & $\mathbf{0.17^\circ}$ \\
        $g{=}2$    & 0.63 & $27.1^\circ$ & $4.3^\circ$  & $0.46^\circ$ & $5.9^\circ$ \\
        \midrule
        \multicolumn{6}{l}{\emph{ResNet-50 ($n{=}5$)}} \\
        $g{=}0.5$  & 0.04 & $0.4^\circ$  & $0.03^\circ$ & $0.00^\circ$ & $0.01^\circ$ \\
        $g{=}1$    & 0.34 & $7.0^\circ$  & $0.66^\circ$ & $0.07^\circ$ & $0.24^\circ$ \\
        $g^\star{=}1.15$ & 0.51 & $12.0^\circ$ & $1.2^\circ$ & $0.12^\circ$ & $0.48^\circ$ \\
        \textbf{Trained} & \textbf{0.52} & $\mathbf{17.0^\circ}$ & $\mathbf{1.4^\circ}$ & $\mathbf{0.15^\circ}$ & $\mathbf{0.65^\circ}$ \\
        $g{=}2$    & 2.29 & $40.6^\circ$ & $7.8^\circ$  & $0.83^\circ$ & $6.6^\circ$ \\
        \midrule
        \multicolumn{6}{l}{\emph{ResNet-101 ($n{=}22$)}} \\
        $g{=}0.5$  & 0.05 & $0.7^\circ$  & $0.05^\circ$ & $0.01^\circ$ & $0.02^\circ$ \\
        \textbf{Trained} & \textbf{0.30} & $\mathbf{15.3^\circ}$ & $\mathbf{1.4^\circ}$ & $\mathbf{0.15^\circ}$ & $\mathbf{0.74^\circ}$ \\
        $g^\star{=}0.95$ & 0.30 & $8.9^\circ$ & $0.83^\circ$ & $0.08^\circ$ & $0.29^\circ$ \\
        $g{=}1$    & 0.35 & $10.3^\circ$ & $0.97^\circ$ & $0.10^\circ$ & $0.36^\circ$ \\
        $g{=}2$    & 2.33 & $39.6^\circ$ & $5.9^\circ$  & $0.63^\circ$ & $6.4^\circ$ \\
        \midrule
        \multicolumn{6}{l}{\emph{Swin-T ($n{=}6$)}} \\
        $g{=}0.5$  & 0.15 & $1.7^\circ$  & $0.17^\circ$ & $0.02^\circ$ & $0.00^\circ$ \\
        $g{=}1$    & 0.48 & $17.2^\circ$ & $1.8^\circ$  & $0.18^\circ$ & $0.10^\circ$ \\
        \textbf{Trained} & \textbf{0.87} & $\mathbf{19.5^\circ}$ & $\mathbf{4.3^\circ}$ & $\mathbf{1.02^\circ}$ & $\mathbf{2.7^\circ}$ \\
        $g^\star{=}1.8$ & 0.89 & $47.6^\circ$ & $7.1^\circ$ & $0.74^\circ$ & $6.6^\circ$ \\
        $g{=}2$    & 0.98 & $52.7^\circ$ & $8.7^\circ$  & $0.91^\circ$ & $10.5^\circ$ \\
        \bottomrule
    \end{tabular}
\end{table}

\paragraph{Results.}
\Cref{tab:app-random-init} supports two observations.

\emph{(i)~The limit exists for every architecture.}
For every row, trained or random, the Euler error falls by roughly $10\times$ per
decade of $R$, the first-order rate (trained Swin-T is slower between $R{=}10$ and
$R{=}100$), and Euler at $R{=}1000$ is within $0.1^\circ$ of the reference.
The same holds at the larger gains not shown, with two numerical exceptions that
confirm the mechanism rather than contradict it.
ResNet at $g\ge4$ overflows in float32: without a normalisation inside the block,
$\|f_i(x)\|$ grows with $\|x\|$, so the state grows exponentially ($\rho\approx18$ per block at
$g{=}4$).
Swin at $g{=}8$ is still $15.7^\circ$ away at $R{=}1000$: the attention logits are so large
that the softmax is nearly a hard selection, the field becomes very stiff and a finer
step is needed.
Convergence of the refinement to a single $\hat x_T$ is therefore a property of the
residual parameterisation, not something learned.

\emph{(ii)~The native gap is of the order set by $\rho$, and training moves it in an
architecture-dependent direction.}
Within each architecture the distance from the single-step path ($R{=}1$) to the limit
grows monotonically with $\rho$, and with $\rho\approx0.3$--$0.9$ every trained network
lies $11$--$24^\circ$ away: one Euler step of size~$1$ is far from tracking the flow.
At matched $\rho$, however, the trained and random networks differ, and not in a
consistent direction.
Trained Swin-T and ConvNeXt-T are \emph{closer} to their limit than a random field of the
same strength ($19.5^\circ$ vs.\ $47.6^\circ$ and $24.4^\circ$ vs.\ $30.2^\circ$), the
weight-tied model is level with it ($11.3^\circ$ vs.\ $11.9^\circ$), and both ResNets are
\emph{farther} ($17.0^\circ$ vs.\ $12.0^\circ$ and $15.3^\circ$ vs.\ $8.9^\circ$).
RK4 at $\Delta t{=}1$ splits differently: only Swin-T is closer to its limit than the
matched random field ($2.7^\circ$ vs.\ $6.6^\circ$), while ConvNeXt-T ($4.8^\circ$ vs.\
$0.9^\circ$), the tied stage and both ResNets are farther.
Training thus changes how well a single step approximates the flow, but there is no
universal tendency for single-use blocks to be better (or worse) one-step solvers than
random ones.
Script: \texttt{scripts/random\_init\_convergence.py}.

\section{Block selection, reordering and duplication}
\label{app:block-ops}

\Cref{sec:weight_tied} trains a stage to use a single function.
Here we ask the opposite question on the trained untied ConvNeXt-T, without any
retraining: can a subset of its stage-3 blocks, reordered or reused, replace the nine
blocks?
Each configuration is a sequence of block indices applied with one Euler step
$\Delta t$, so the horizon is $T{=}L\,\Delta t$ for a sequence of length $L$
(\cref{tab:app-block-ops}; full ImageNet validation).
All rows come from the same sweep as \cref{tab:r-ablation} on the first untied run.
Script: \texttt{scripts/convnext\_interpolation.py}.

\begin{table}[t]
    \centering
    \caption{Untied ConvNeXt-T stage~3 replaced by sequences of its own blocks, top-1
    (\%). $T$: horizon $L\,\Delta t$. Native nine blocks: $\accUntiedSZero$.}
    \label{tab:app-block-ops}
    \small
    \setlength{\tabcolsep}{3pt}
    \begin{tabular}{lrrr}
        \toprule
        Blocks & $\Delta t$ & $T$ & top-1 \\
        \midrule
        best single block ($3$)           & $9$   & $9$    & 45.15 \\
        best single block ($7$)           & $1$   & $1$    & 49.15 \\
        $0,8$ / $8,0$                     & $4.5$ & $9$    & 22.96 / 6.88 \\
        $1,7$ / $7,1$                     & $4.5$ & $9$    & 57.17 / 28.82 \\
        $2,6$ / $6,2$                     & $4.5$ & $9$    & 29.32 / 4.09 \\
        $3,5$ / $5,3$                     & $4.5$ & $9$    & 49.64 / 15.93 \\
        $4,4$                             & $4.5$ & $9$    & 3.84 \\
        $0,4,8$                           & $4.5$ & $13.5$ & 2.92 \\
        $0,4,8$                           & $3$   & $9$    & 42.56 \\
        $0,4,8$                           & $2.25$& $6.75$ & 64.97 \\
        $(0,4,8)\times3$                  & $1$   & $9$    & 25.81 \\
        $0,0,2,2,4,4,6,6,8$               & $1$   & $9$    & 70.80 \\
        $0,0,0,3,3,3,6,6,6$               & $1$   & $9$    & 58.93 \\
        $0,0,0,0,4,8,8,8,8$               & $1$   & $9$    & 2.73 \\
        \bottomrule
    \end{tabular}
\end{table}

No single block suffices: the best one reaches $45.2\%$ when integrated over the whole
horizon in one step (block $3$) and $49.2\%$ with a unit step (block $7$).
With two blocks the original order wins in all four pairs we tested in both orders,
by $16.1$ to $33.7$ points.
Using every other block twice keeps $70.8\%$, the best substitute we found, whereas
cycling blocks $0,4,8$ three times gives $25.8\%$.
The blocks are therefore not interchangeable copies of one operation, consistent
with the nearly orthogonal increments of \cref{sec:coherence} and with
the finding that repeating one middle layer is the most harmful intervention in
pretrained transformers~\citep{sun2025painters}.

\paragraph{Equispaced subsets at fixed horizon.}
\Cref{tab:app-equispaced} reports the systematic family used in
\cref{fig:block-evals}: for each length $L{=}1{\ldots}9$, the indices
$\mathrm{round}(\mathrm{linspace}(0,8,L))$ (duplicates removed) with step
$\Delta t{=}9/L$, so $T{=}9$.
$L{=}2$ and $L{=}3$ reproduce the App.~\ref{app:block-ops} rows for $\{0,8\}$ and
$\{0,4,8\}$; $L{=}9$ recovers the native stage.
Script: \texttt{paper/scripts/plot\_block\_evals.py} (calls the same validation path as
\texttt{scripts/convnext\_interpolation.py}).

\begin{table}[t]
    \centering
    \caption{Equispaced untied stage-3 subsets at $T{=}9$, ImageNet top-1 (\%).
    Indices: $\mathrm{round}(\mathrm{linspace}(0,8,L))$, unique, order preserved.}
    \label{tab:app-equispaced}
    \small
    \setlength{\tabcolsep}{3pt}
    \begin{tabular}{lrrr}
        \toprule
        $L$ & Blocks & $\Delta t$ & top-1 \\
        \midrule
        $1$ & $0$                         & $9$     & 4.34 \\
        $2$ & $0,8$                       & $4.5$   & 22.96 \\
        $3$ & $0,4,8$                     & $3$     & 42.56 \\
        $4$ & $0,3,5,8$                   & $2.25$  & 69.45 \\
        $5$ & $0,2,4,6,8$                 & $1.8$   & 73.61 \\
        $6$ & $0,2,3,5,6,8$               & $1.5$   & 78.33 \\
        $7$ & $0,1,3,4,5,7,8$             & $1.286$ & 80.64 \\
        $8$ & $0,1,2,3,5,6,7,8$           & $1.125$ & 81.21 \\
        $9$ & $0,1,2,3,4,5,6,7,8$         & $1$     & 81.91 \\
        \bottomrule
    \end{tabular}
\end{table}

\section{Bilinear weight interpolation}
\label{app:bilinear}

Continuous-in-depth work treats the weights as a function of depth $\theta(t)$ expanded
in a basis~\citep{queiruga2020continuousindepthneuralnetworks}.
The piecewise-constant basis recovers a ResNet, and multi-level training refines depth
by copying adjacent blocks~\citep{chang2018multilevel}; smoother bases are a natural
alternative.
We test the simplest one, linear interpolation between consecutive blocks,
\begin{equation}
    \theta(t) \;=\; (1-\alpha)\,\theta_i + \alpha\,\theta_{i+1},
    \qquad \alpha = t - i.
    \label{eq:bilinear-theta}
\end{equation}
Replacing the piecewise-constant schedule $\theta_t=\theta_{\lfloor t\rfloor}$ by~\eqref{eq:bilinear-theta}
hurts every model we tested: at $R{=}128$ the drop against the piecewise-constant schedule is between $\bilinearDropLow$ and $\bilinearDropHigh$
points (\cref{tab:app-bilinear}).
Nothing aligns the hidden units of consecutive blocks; as for independently trained
networks, averaging weights that are not permutation-aligned need not give a functional
intermediate~\citep{entezari2022permutation,ainsworth2023gitrebasin}.

\begin{table}[t]
    \centering
    \caption{Bilinear weight interpolation, Euler, top-1 (\%). $\Delta$: against the
    piecewise-constant schedule at the same $R$ (\cref{tab:r-ablation}).
    CNX-T: first untied run.}
    \label{tab:app-bilinear}
    \small
    \setlength{\tabcolsep}{2.8pt}
    \begin{tabular}{lrrrr}
        \toprule
        $R$ & CNX-T & Swin-T & R-50 & R-101 \\
        \midrule
        1   & 81.91 & 81.08 & 80.34 & 81.67 \\
        2   & 79.71 & 78.93 & 74.95 & 72.55 \\
        4   & 76.32 & 75.42 & 70.60 & 62.42 \\
        10  & 74.09 & 73.28 & 68.58 & 58.73 \\
        128 & 73.33 & 72.14 & 67.77 & 57.73 \\
        \midrule
        $\Delta$ at $R{=}128$ & $-7.7$ & $-8.2$ & $-11.7$ & $-23.3$ \\
        \bottomrule
    \end{tabular}
\end{table}

\begin{figure}[t]
    \centering
    \includegraphics[width=\linewidth]{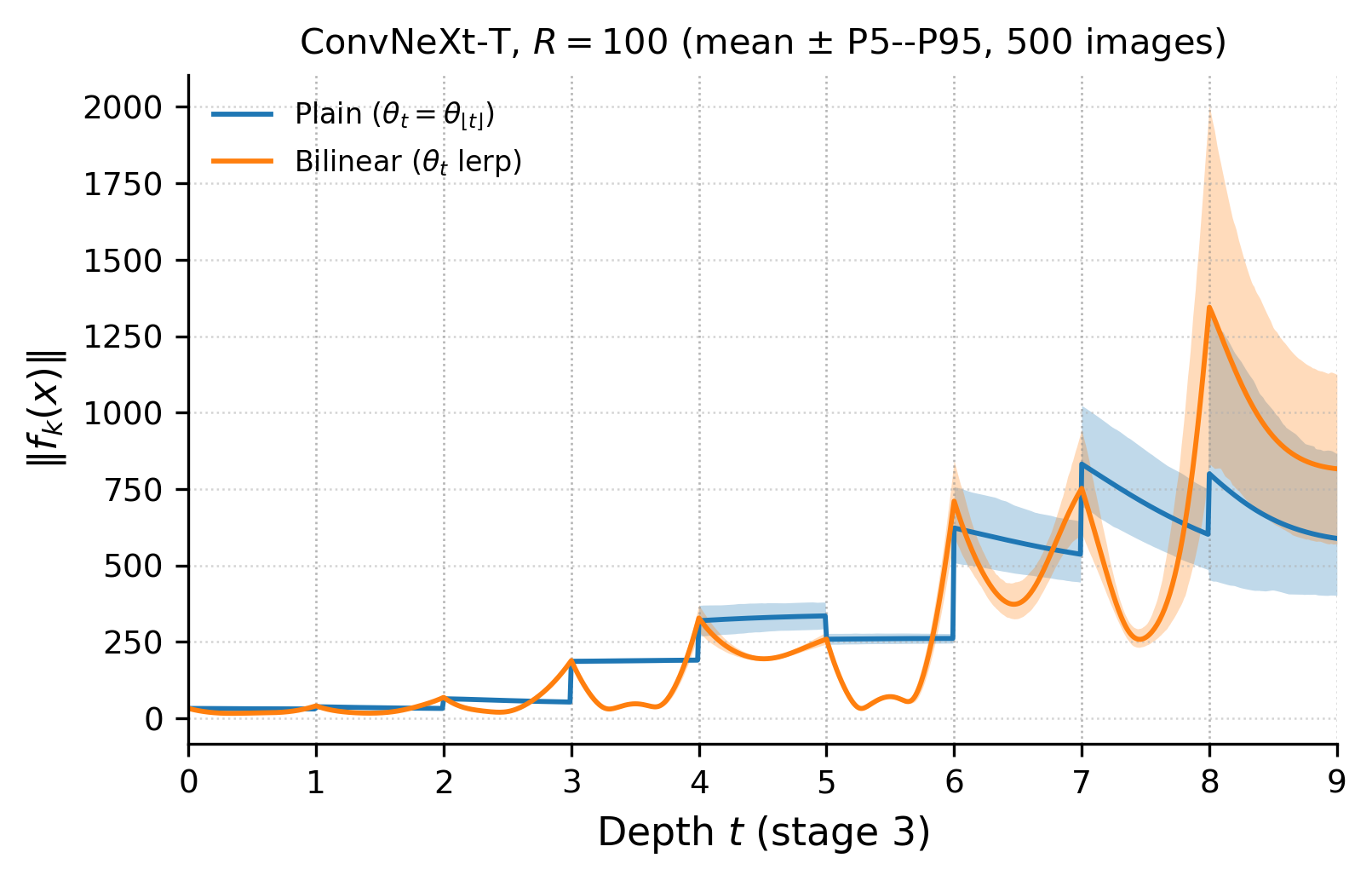}
    \caption{ConvNeXt-T residual norm along stage~3 at $R{=}100$:
    piecewise-constant against bilinear weights (mean and P5--P95 over 500 images).}
    \label{fig:bilinear-norm}
\end{figure}

\Cref{fig:bilinear-norm} shows the ConvNeXt residual-field norm under the piecewise-constant and bilinear
schedules at $R{=}100$.
The piecewise-constant schedule keeps the staircase of \cref{fig:refinement}~(right);
bilinear adds high-frequency oscillation between block boundaries while preserving the
same global growth of $\|f\|$.
Bands are P5--P95 across 500 validation images (same suite as \cref{fig:refinement}).

\section{Massive activations in stage~3}
\label{app:massive-activations}

\Cref{sec:massive_activations} summarises the outliers found in stage~3 of ConvNeXt and Swin.
Here we detail how they are identified, how we ablate the ConvNeXt channel and what their kinematics look like.
Throughout, we use ``massive activation'' loosely for channels or tokens that exceed all others by more than an order of magnitude.
On the shared and untied ConvNeXt the stage-3 exit also meets the numerical criterion of \citet{sun2024massiveactivationslargelanguage} (magnitude above $100$ and about $10^3$ times the median), although here the dominant channel is large at every position rather than at a few tokens, a pattern closer to the uniformly large feature dimension that \citet{sun2024massiveactivationslargelanguage} report for MAE ViTs and do not count as massive: at every spatial position $\max_c|x_c|>100$, and the median over positions of $\max_c|x_c|/\mathrm{median}_c|x_c|$ is about $1.1{\times}10^3$ (shared, $N{=}500$); in the untied runs the dominant channel
carries $97$--$98\%$ of the stage-3 exit energy.
In Swin the corner tokens fail that channel-wise test (ratios of about $16$), so the label there refers only to their outlying L2 norms.

\begin{figure}[t]
    \centering
    \includegraphics[width=\linewidth]{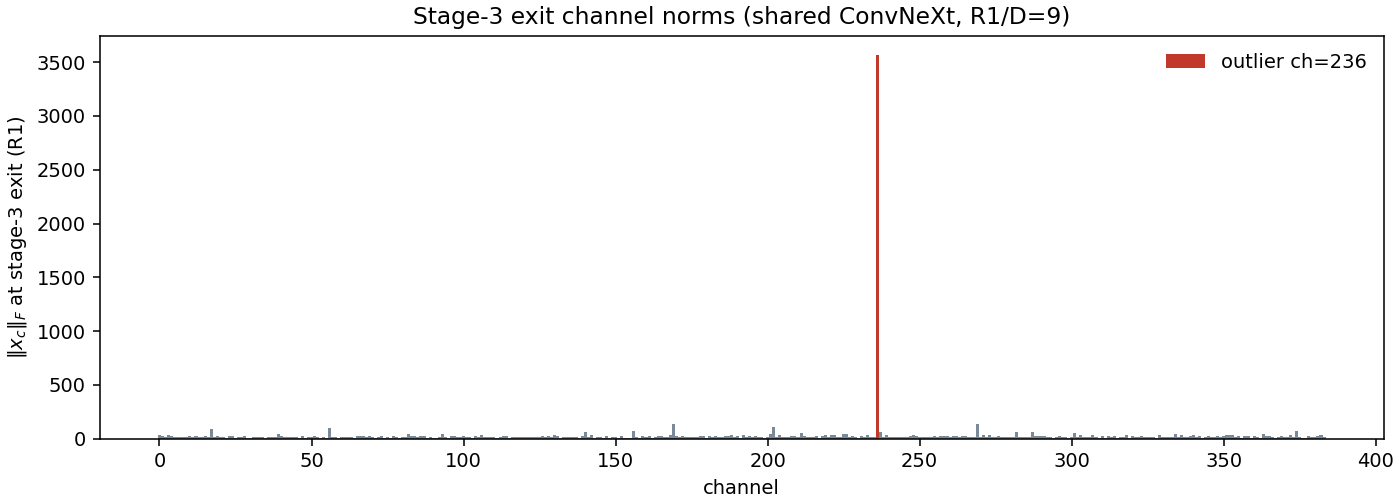}
    \caption{Stage-3 exit channel norms on the shared ConvNeXt ($R{=}1$, $9$ applications). Channel~$236$ (red) is the massive activation used in the ablations below.}
    \label{fig:massive-norms}
\end{figure}

\paragraph{Detection.}
On the shared ConvNeXt we integrate the native stage-3 schedule ($9$ applications of the shared block, $\Delta t{=}1$, Euler) on a single ImageNet validation image and rank the $384$ channels by the Frobenius norm $\|x_c\|_F$ of the stage-3 state just before LayerNorm and downsampling.
Channel~$236$ dominates by more than an order of magnitude ($\|x_{236}\|_F\approx 3.6{\times}10^3$ vs.\ $\approx 1.4{\times}10^2$ for the runner-up; \cref{fig:massive-norms}).
The same index remains the top channel under the refined schedule ($R{=}10$, $90$ applications, $\Delta t{=}0.1$), so the outlier is not an artefact of the unit-step discretisation.
An analogous ranking on the untied ConvNeXt-T likewise isolates one channel of comparable relative size (channel~$227$ in the first run, $270$ in the second; the second tied run also uses channel~$270$); ResNet stage~3 has no channel of this dominance.

\begin{figure}[t]
    \centering
    \includegraphics[width=0.85\linewidth]{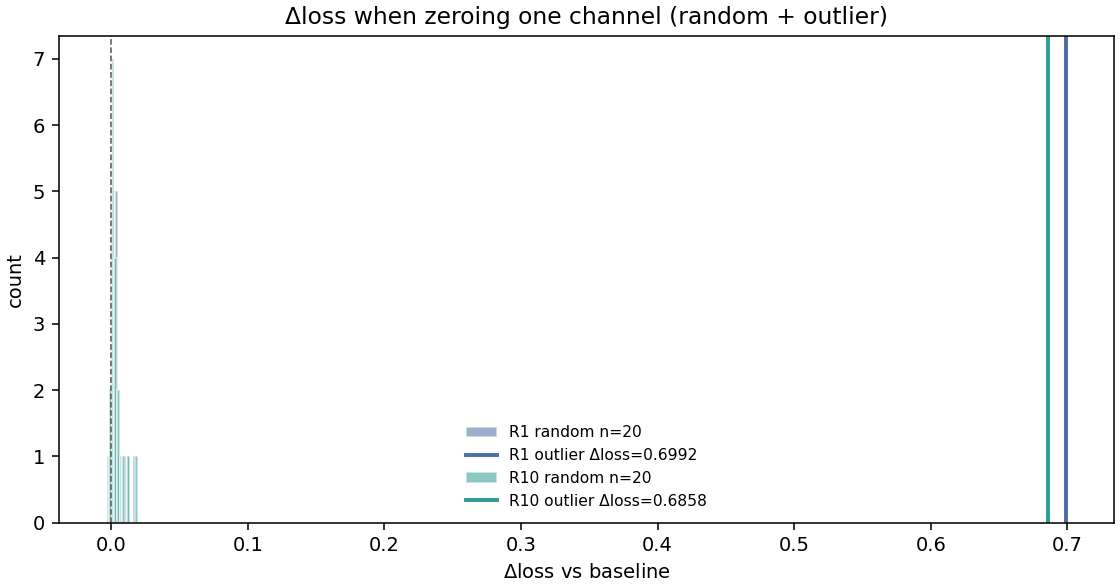}
    \caption{$\Delta$loss vs.\ baseline when zeroing one stage-3 channel on the shared ConvNeXt. Random channels ($n{=}20$ per $R$) cluster near zero; the outlier (vertical lines) sits near $\Delta\mathrm{loss}\approx 0.7$ for both $R{=}1$ and $R{=}10$.}
    \label{fig:massive-delta-loss}
\end{figure}

\paragraph{Zeroing protocol.}
To test functional importance we re-run the full ImageNet validation pass while forcing the selected channel to zero after \emph{every} residual step of stage~3 (stem and stages~1--2,~4 are untouched).
We compare three conditions under both the native ($R{=}1$) and refined ($R{=}10$) shared schedules, always at the trained horizon $T{=}9$:
(i)~baseline, no channel forced;
(ii)~outlier, channel~$236$ zeroed;
(iii)~random controls, each of $20$ channels drawn uniformly from $\{0,\ldots,383\}\setminus\{236\}$ (seed~$0$) zeroed independently.
\Cref{tab:app-massive-zero} reports top-1 and cross-entropy; \cref{fig:massive-delta-loss} shows the corresponding $\Delta$loss histogram.
Zeroing the outlier costs about $12.5$~pp of top-1 and raises the loss by $\approx 0.69$, while every random channel stays within $0.3$~pp and $\Delta\mathrm{loss}\le 0.02$.
The drop is essentially unchanged from $R{=}1$ to $R{=}10$, so the channel remains critical under refinement.

\begin{table}[t]
    \centering
    \caption{Shared ConvNeXt-T ImageNet validation when zeroing one stage-3 channel after every residual step. Random: mean and range over $20$ channels.}
    \label{tab:app-massive-zero}
    \small
    \setlength{\tabcolsep}{3pt}
    \resizebox{\linewidth}{!}{%
    \begin{tabular}{llrrr}
        \toprule
        $R$ & condition & top-1 (\%) & loss & $\Delta$loss \\
        \midrule
        1  & baseline            & 80.34 & 0.896 & -- \\
        1  & zero ch~$236$       & 67.81 & 1.595 & $+0.699$ \\
        1  & zero random ($n{=}20$) & $80.25$ [$80.05$,\,$80.38$] & -- & $\le 0.018$ \\
        \midrule
        10 & baseline            & 80.14 & 0.904 & -- \\
        10 & zero ch~$236$       & 67.59 & 1.590 & $+0.686$ \\
        10 & zero random ($n{=}20$) & $80.11$ [$79.85$,\,$80.18$] & -- & $\le 0.019$ \\
        \bottomrule
    \end{tabular}%
    }
\end{table}

These numbers show that the trained network relies on this channel, but not that a massive channel is necessary: zeroing it also removes its contribution to the LayerNorm statistics at every spatial position and therefore rescales all other channels.

\paragraph{Interventions at the stage-3 exit.}
Zeroing a channel after every step changes the whole trajectory.
A milder test replaces one channel only at the stage-3 exit, the input of the
LayerNorm and downsampling, either by zero or by its per-position mean over the $500$
images of the main text, on all five ConvNeXt models (\cref{tab:app-exit-ablation};
script \texttt{scripts/late\_channel\_ablation.py}).
Channels are ranked by their mean energy $\sum_{H,W}x_c^2$ at the exit.
Zeroing the dominant channel costs $11$ to $14$ points everywhere, but replacing it by
its mean costs only $\massiveMeanCostLow$ to $\massiveMeanCostHigh$: most of the damage
of zeroing comes from the change of the LayerNorm statistics at every position, not
from the input-dependent part of the channel.
The second channel is inert in every model (at most $\secondChannelCost$ points either
way, as for random channels), including the first untied run, where it holds half of
the exit energy (\cref{app:seeds}).

\begin{table}[t]
    \centering
    \caption{Top-1 change (points) when one stage-3 exit channel is replaced by zero or by
    its per-position mean (full validation).
    Ch.: rank-1 / rank-2 channel index.
    Random: worst of $10$ random channels, zeroed.}
    \label{tab:app-exit-ablation}
    \small
    \setlength{\tabcolsep}{2.6pt}
    \resizebox{\linewidth}{!}{%
    \begin{tabular}{lrrrrrrr}
        \toprule
        Model & top-1 & Ch. & 1st: zero & 1st: mean & 2nd: zero & 2nd: mean & random \\
        \midrule
        Untied, run 1   & 81.91 & 227 / 11  & $-12.38$ & $-1.21$ & $-0.03$ & $-0.06$ & $-0.05$ \\
        Untied, run 2   & 81.60 & 270 / 297 & $-11.19$ & $-1.03$ & $-0.04$ & $-0.04$ & $-0.05$ \\
        Untied, $5{\times}10^{-4}$ & 80.96 & 195 / 136 & $-11.82$ & $-1.47$ & $-0.11$ & $-0.01$ & $-0.09$ \\
        Tied, run 1     & 80.34 & 236 / 17  & $-12.55$ & $-1.36$ & $-0.04$ & $-0.03$ & $-0.22$ \\
        Tied, run 2     & 80.38 & 270 / 307 & $-14.21$ & $-1.46$ & $+0.01$ & $-0.00$ & $-0.19$ \\
        \bottomrule
    \end{tabular}%
    }
\end{table}

\begin{figure*}[t]
    \centering
    \includegraphics[width=0.49\textwidth]{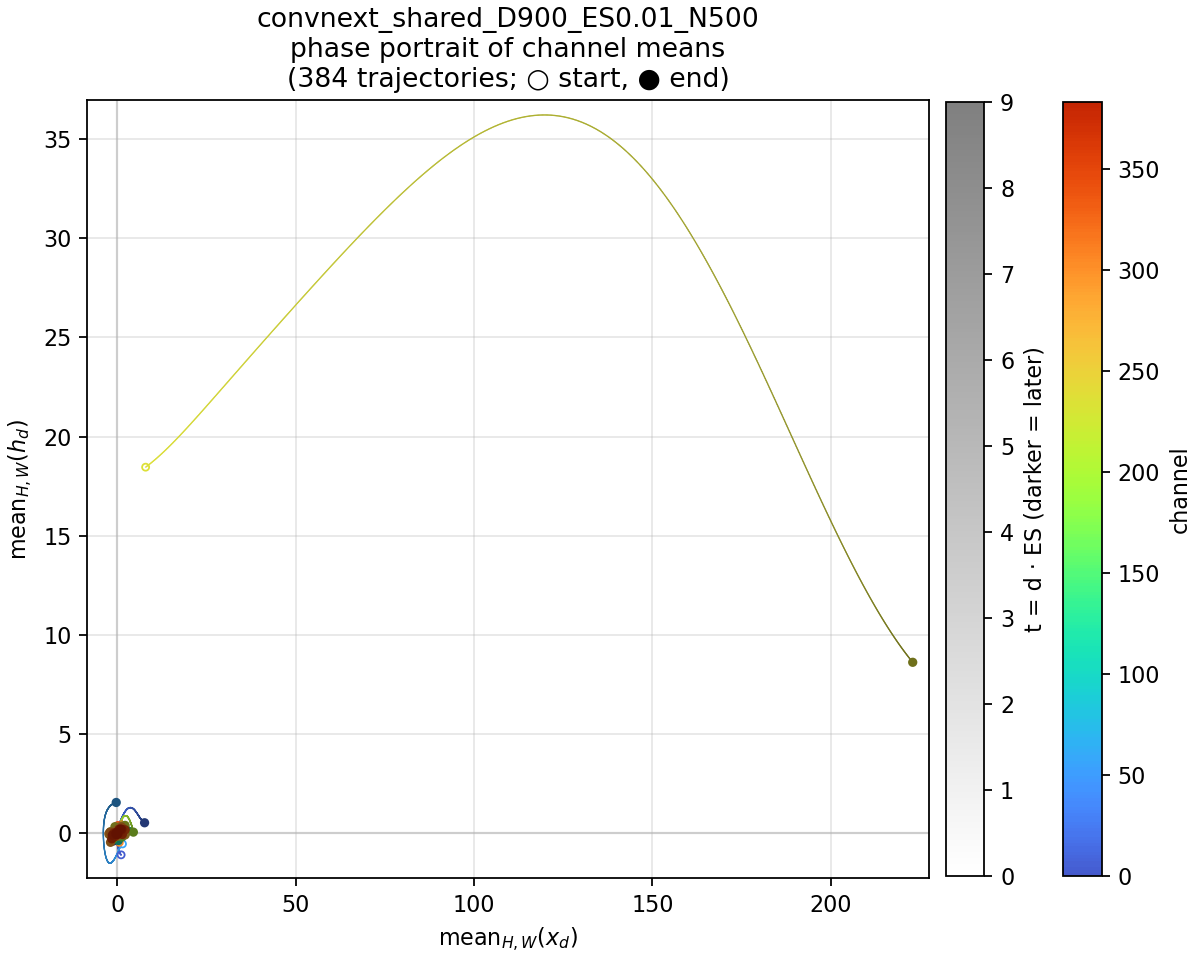}%
    \hfill
    \includegraphics[width=0.49\textwidth]{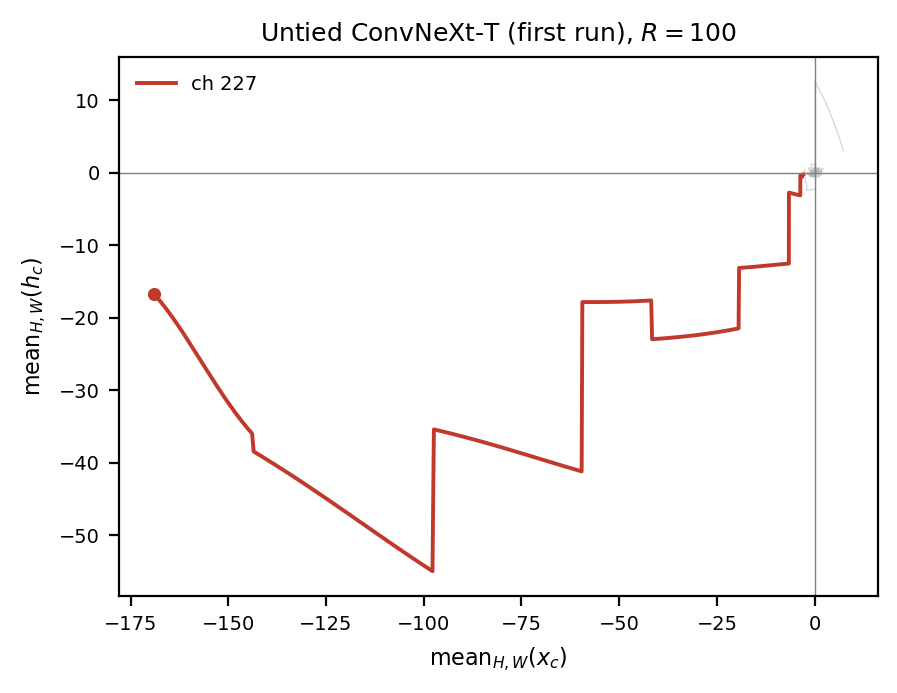}
    \caption{Phase portraits of stage-3 channel means $(\mathrm{mean}_{H,W}(x_d),\,\mathrm{mean}_{H,W}(h_d))$ over $T{=}9$ ($\Delta t{=}0.01$, $N{=}500$ images).
    \textbf{Left:} shared ConvNeXt ($900$ applications of the shared block).
    \textbf{Right:} untied ConvNeXt-T, first run ($R{=}100$).
    One channel reaches spatial means more than an order of magnitude larger than those of the remaining 383 channels, which stay close to the origin.}
    \label{fig:massive-phase}
\end{figure*}

\paragraph{Phase portraits.}
\Cref{fig:massive-phase} plots, for every stage-3 channel, the trajectory of spatial means $(\mathrm{mean}_{H,W}(x_d),\,\mathrm{mean}_{H,W}(h_d))$ over $T{=}9$ at $\Delta t{=}0.01$ ($N{=}500$ validation images).
In the shared model the outlier traces a smooth arc: the residual mean $\mathrm{mean}(h)$ rises then falls while the state mean $\mathrm{mean}(x)$ keeps growing, matching the early acceleration and late velocity drop reported in the main text.
In the untied ConvNeXt-T (first run) the dominant channel advances in a block-wise sawtooth and moves away from the origin, its magnitude growing with negative sign: its velocity jumps at every block boundary, grows with the channel inside most blocks and is braked only by the last block.
In both models the spatial means of the remaining $383$ channels stay close to the origin.
This dominance is why we exclude the outlier channel when computing the trajectory-geometry metrics of the main text; the forward pass itself is left unchanged.

\begin{figure*}[t]
    \centering
    \includegraphics[width=0.49\textwidth]{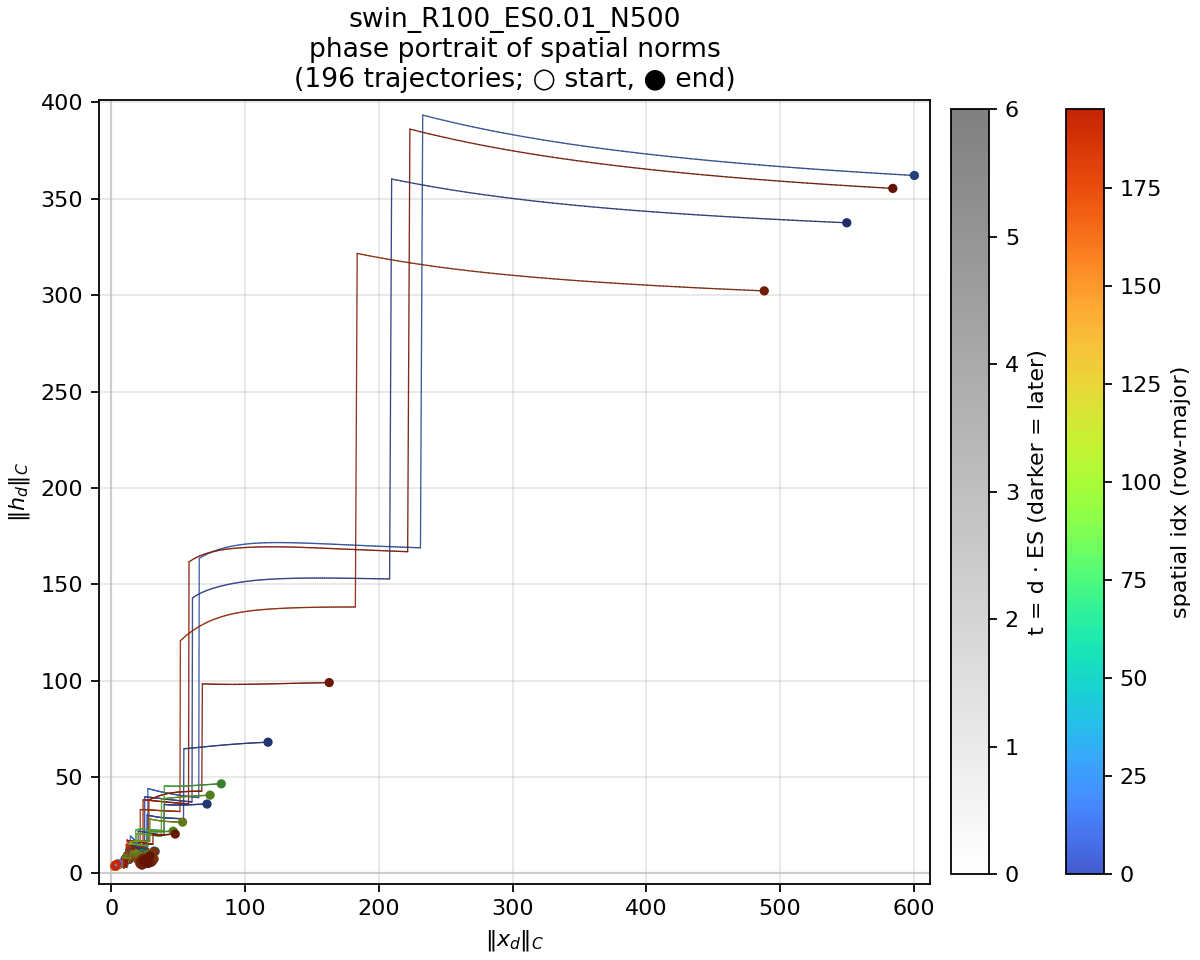}%
    \hfill
    \includegraphics[width=0.49\textwidth]{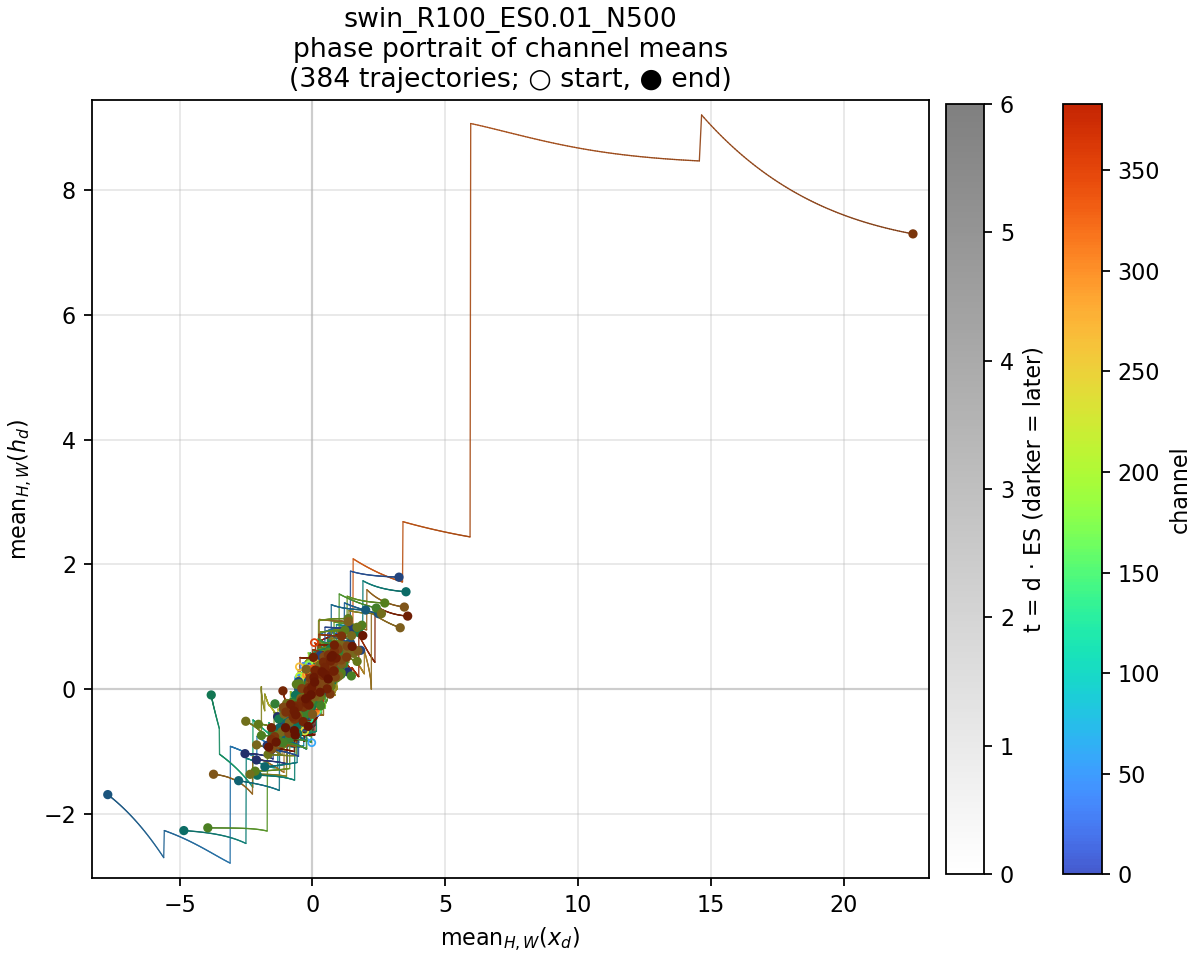}
    \caption{Swin-T stage~3 ($R{=}100$, $\Delta t{=}0.01$, $T{=}6$, $N{=}500$ images).
    \textbf{Left:} one trajectory per spatial position, $(\|x_d\|_C,\,\|h_d\|_C)$; the four outlying trajectories are the corner tokens.
    \textbf{Right:} one trajectory per channel, $(\mathrm{mean}_{H,W}(x_d),\,\mathrm{mean}_{H,W}(h_d))$; one channel grows above the rest in a block-wise sawtooth.}
    \label{fig:swin-massive}
\end{figure*}

\begin{figure*}[t]
    \centering
    \includegraphics[width=\textwidth]{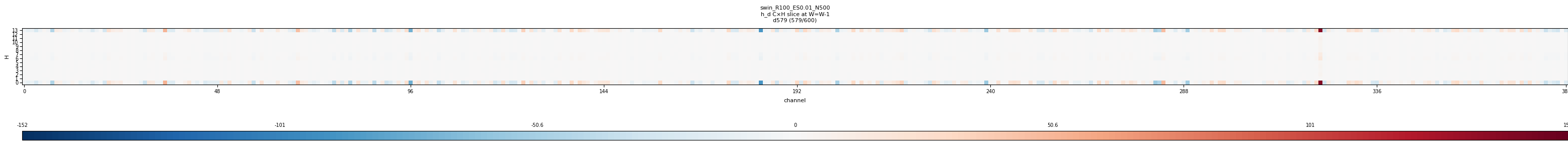}\\[0.5em]
    \includegraphics[width=\textwidth]{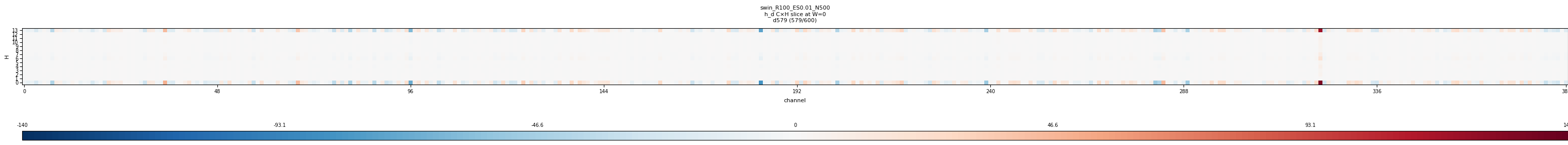}
    \caption{Residual $h_d$ of Swin-T stage~3 at step $d{=}579$ (last block), averaged over $500$ images and shown as channel by height slices at the last column (\textbf{top}) and at $W{=}0$ (\textbf{bottom}). Rows $0$ and $13$ of each panel are the four corner tokens, which share the same dominant channels and signs.}
    \label{fig:swin-corner-slice}
\end{figure*}

\paragraph{Swin.}
In Swin-T the outliers are concentrated in tokens rather than channels, so means hide them: averaging over channels cancels coordinates of opposite sign, and averaging over positions dilutes four tokens among $196$.
We therefore plot, for each stage-3 position, the norm over channels of the state $\|x_d\|_C$ against that of the residual $\|h_d\|_C$ (\cref{fig:swin-massive}, left).
The four corner tokens end the stage with norms of about $500$ to $600$, whereas the median norm over the remaining $192$ positions is $23$.
Most of this growth happens in the last two of the six blocks, where the norm increases by almost the full integral of $\|h_d\|_C$. Since the per-step change of the norm is at most $\Delta t\,\|h_d\|_C$, with equality only when $h_d$ is parallel to $x_d$, these blocks amplify the corner tokens along their own direction, and the tokens are still growing when the stage ends.
Averaged over $500$ images, the corner tokens still show large values in the same few channels with the same signs (\cref{fig:swin-corner-slice}), which suggests a mechanism largely independent of the input.
Averaging over positions instead (\cref{fig:swin-massive}, right), one channel grows above the rest in a block-wise sawtooth similar to that of the untied ConvNeXt, but its final spatial mean is only about three times that of the next largest channel.

\paragraph{Interpretation.}
Massive activations arise in pre-norm residual blocks and are suppressed when the
vector-wise normalisation is replaced by an element-wise one~\citep{pmlr-v306-sun26d}.
This fits what we see: ConvNeXt and Swin normalise each position across channels with
LayerNorm, whereas BatchNorm~\citep{ioffe2015batchnorm} in ResNet normalises each
channel independently; ResNet stage~3 shows no outlier.
A channel-concentrated pattern has also been reported for diffusion
transformers~\citep{gan2025ditf}.
In language models massive activations are injected by a few early blocks and then stay
nearly constant until late blocks remove them, acting as fixed bias
terms~\citep{sun2024massiveactivationslargelanguage,pmlr-v306-sun26d}.
The ConvNeXt channel instead evolves throughout the stage with the same kinematic
profile as the rest of the state (\cref{fig:massive-phase}).
In the shared model the explicit parameters are identical at every step, so the block
can access depth only through the state.
We conjecture that this channel provides that signal, as an autonomous system can
emulate a non-autonomous one by carrying time as an extra state
variable~\citep{strogatz2015nonlinear}, which time-dependent Neural ODEs implement
explicitly~\citep{dupont2019augmented}.
Our observations are consistent with this reading but do not establish it.

\paragraph{Open questions.}
The set-to-mean intervention of \citet{sun2024massiveactivationslargelanguage} above
separates the channel from the renormalisation at the stage-3 exit; applying it after
every step, as in the zeroing protocol, would do the same along the trajectory.
Tracking the ratio between the channel and the RMS of the remaining channels along depth separates the two readings of \cref{sec:massive_activations}: as an implicit parameter the ratio should stay roughly constant, whereas as a depth signal it should vary systematically with $t$, particularly in the shared model.
A finer characterisation of the Swin corner tokens, including how they evolve after stage~3, is left for future work.

\FloatBarrier

\section{Per-coordinate statistics are set by the Gram matrix}
\label{app:per-coordinate}

One can also summarise the stage-3 trajectories with statistics of
individual feature coordinates: how often a coordinate changes sign between consecutive
blocks, how much of its travel does not contribute to its net displacement and how
often it reverses twice or more.
Such statistics depend on the feature basis, which is not privileged: a rotation of the
channels that is absorbed by the adjacent linear layers leaves the network's function
unchanged and changes them.
This appendix shows that, for these trajectories, they are almost entirely determined
by the Gram matrix $G$ of the block increments, so they carry no information beyond the
basis-independent statistics of \cref{sec:coherence}.

\paragraph{Statistics.}
For each image, with the two dominant channels removed, write $\Delta x_{k,i}$ for the change
of coordinate $i$ over the unit interval $[k,k{+}1]$ and
$\mathrm{net}_i=\sum_k\Delta x_{k,i}$.
\emph{Excess travel} is $1-\sum_i|\mathrm{net}_i|/\sum_{k,i}|\Delta x_{k,i}|$;
the \emph{monotone share} is the mass-weighted share of coordinates whose nine
increments all have the same sign;
the \emph{sign-change rate} is the share of consecutive pairs $(k,k{+}1)$ with opposite
signs;
the \emph{reversed mass} adds $\min(|\Delta x_{k,i}|,|\Delta x_{k+1,i}|)$ over those
pairs, normalised by $\sum_{k,i}|\Delta x_{k,i}|$;
and the \emph{repeated sign-change share} is the mass-weighted share of coordinates that
change sign at least twice.
All statistics use every coordinate.

\paragraph{Surrogates.}
We replace the real increments by two surrogates that keep $G$ and discard everything
else: Gaussian increments with the same Gram matrix, and the real increments after a
random orthogonal rotation of the channels (three seeds each).
\Cref{tab:app-per-coordinate} shows that both reproduce every statistic within $0.04$
on the untied stage (at $R{=}1$ and $R{=}100$) and within $0.07$ on the tied one.
Tied coordinates are slightly more monotone than their surrogates, the only
basis-dependent structure we find.
A sign-change rate of $0.46$ is thus what a consecutive cosine of $0.13$ implies in any
basis, and the random stage, at cosine $0$, has a higher one.
Per spatial position the picture is the same: the cosine between consecutive untied
increments restricted to one position has a 10th percentile of $-0.01$ at $R{=}1$, and
no position has a cosine below $-0.3$.

\begin{table}[t]
    \centering
    \caption{Per-coordinate statistics of stage~3 at integer times ($R{=}100$, $500$
    images, two dominant channels removed; first runs) for the real increments and for Gaussian
    increments with the same Gram matrix (mean over three seeds; std $\le 0.001$).}
    \label{tab:app-per-coordinate}
    \scriptsize
    \setlength{\tabcolsep}{2.5pt}
    \resizebox{\linewidth}{!}{%
    \begin{tabular}{llrrrrr}
        \toprule
        Stage & source & excess & monotone & sign change & reversed & repeated \\
        \midrule
        Random ($g^\ast$) & real      & 0.671 & 0.046 & 0.500 & 0.294 & 0.966 \\
        Untied            & real      & 0.504 & 0.200 & 0.459 & 0.252 & 0.915 \\
        Untied            & same Gram & 0.528 & 0.162 & 0.458 & 0.272 & 0.918 \\
        Tied              & real      & 0.191 & 0.734 & 0.115 & 0.018 & 0.140 \\
        Tied              & same Gram & 0.226 & 0.673 & 0.125 & 0.020 & 0.161 \\
        \bottomrule
    \end{tabular}%
    }
\end{table}

\paragraph{Gaussian prediction.}
If two increments are jointly Gaussian across coordinates with correlation $c$, a
coordinate changes sign with probability $\arccos(c)/\pi$.
With the measured consecutive cosine, this predicts a sign-change rate of $0.458$ for
the untied stage at $R{=}1$, against $0.458$ measured, and $0.221$ for the tied stage,
against $0.183$ measured; the prediction and the measurement correlate at $0.89$ to
$0.91$ across images and block pairs, and random blocks give $0.500$.

\paragraph{A nuance on the rotation argument.}
A literal channel-wise rotation absorbed by the adjacent linear layers would leave the
network's function unchanged and would change the per-coordinate statistics.
ConvNeXt is not quite that object: the depthwise convolution, the per-channel
LayerScale and the gains of LayerNorm all act per channel, and the massive activation
shows that the channel basis is partly privileged
(\cref{app:massive-activations}).
The empirical result nevertheless stands: Gaussian and randomly rotated surrogates that
keep $G$ reproduce the per-coordinate statistics to the tolerances above, so those
statistics add nothing beyond the Gram geometry of \cref{sec:coherence}.

\begin{figure*}[t]
    \centering
    \includegraphics[width=\textwidth]{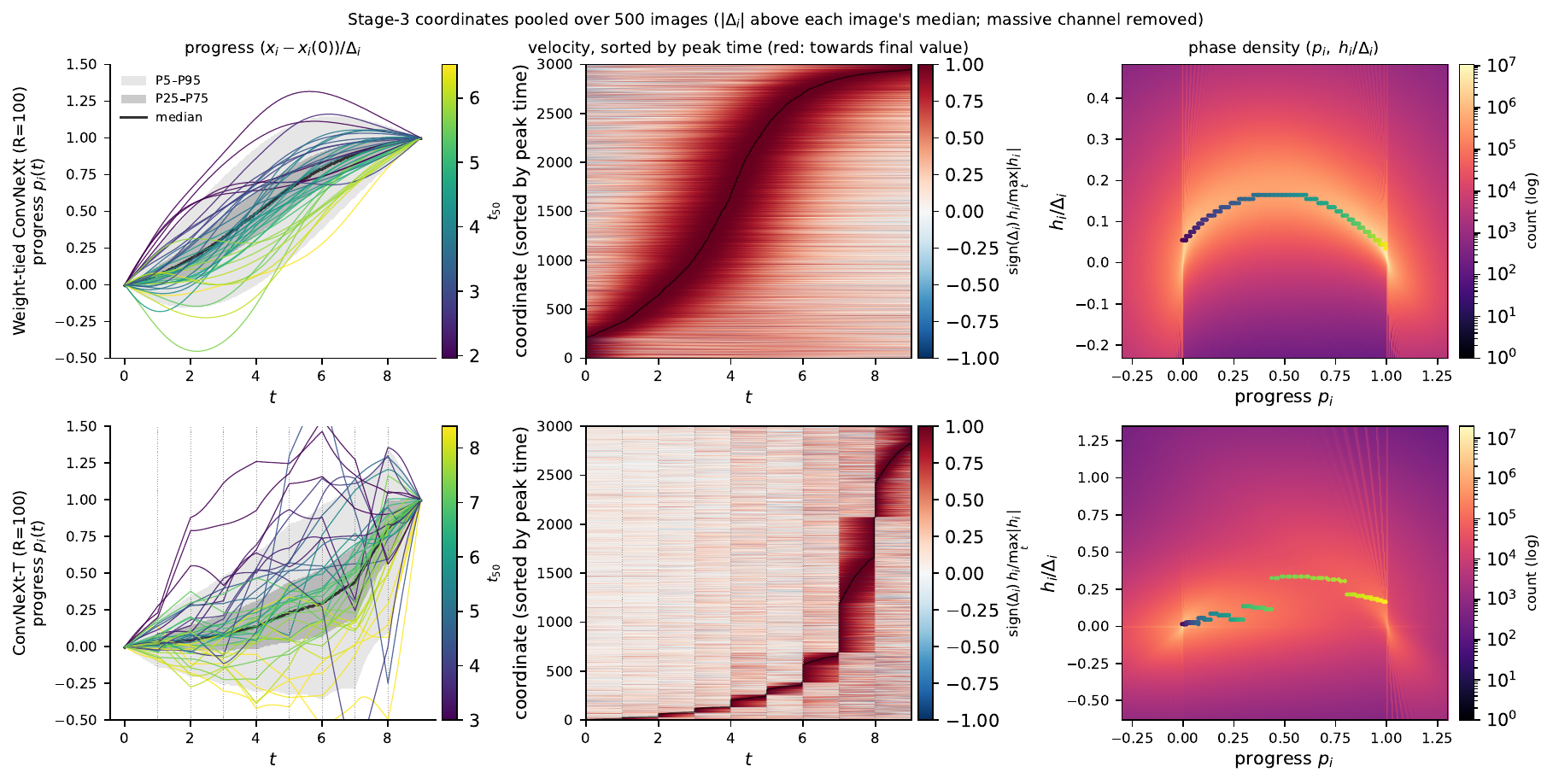}
    \caption{Stage-3 coordinates pooled over $500$ images ($R{=}100$; two dominant
    channels removed; first runs).
    \textbf{Top:} weight-tied ConvNeXt; \textbf{bottom:} untied ConvNeXt-T.
    \textbf{Left:} per-coordinate progress $p_i(t)$ (median and P5--P95; thin lines:
    random coordinates).
    \textbf{Middle:} velocity toward the final value, coordinates sorted by peak time
    (red: toward the end state; blue: away).
    \textbf{Right:} phase density $(p_i,\,h_i/\mathrm{net}_i)$.}
    \label{fig:pooled-dynamics}
\end{figure*}

\paragraph{Pooled coordinates.}
\Cref{fig:pooled-dynamics} shows the per-coordinate progress
$p_i(t)=(x_i(t)-x_i(0))/\mathrm{net}_i$ pooled over images.
The tied coordinates advance mostly monotonically, while the untied ones change course
at block boundaries: across one boundary $\signFlipBoundary\%$ of the coordinates of the
velocity change sign, against $\signFlipInsideUntied\%$ per micro-step inside a block.
By the argument above, this is the per-coordinate trace of nearly orthogonal increments,
not evidence that later blocks remove earlier ones; \cref{sec:coherence}
shows that they do not.
Script: \texttt{scripts/undo\_geometry\_audit.py}.

\section{Transport coherence in other architectures}
\label{app:arch-transport}

We compute the Gram statistics of \cref{sec:coherence} at native
resolution ($R{=}1$) on the same $500$ images for stage~3 of the torchvision Swin-T, ResNet-50 and
ResNet-101 and for random stages with Xavier weights at gain $1$ and at the
gain $g^\ast$ that matches the trained field strength (\cref{app:random-init}).
Swin is reported with all tokens and without the four corner tokens
(\cref{app:massive-activations}).
ResNet stages exclude the first block, which has a projection shortcut, and the field
$f_i$ includes the ReLU applied after the sum, so $n{=}5$ and $n{=}22$.
Nine, six or twenty-two orthogonal increments of equal length would give a
straightness of $1/\sqrt n$ (last column).

\begin{table}[t]
    \centering
    \caption{Stage-3 Gram statistics at $R{=}1$ (mean over $500$ images).
    $s_k{<}0$: share of image and block pairs with negative survival;
    $E$: opposed fraction.}
    \label{tab:app-arch-transport}
    \scriptsize
    \setlength{\tabcolsep}{2.2pt}
    \resizebox{\linewidth}{!}{%
    \begin{tabular}{llrrrrrrr}
        \toprule
        Model & init & Str. & $\cos_{k,k+1}$ & $\overline{\cos}$ & $\min s_k$ & $s_k{<}0$ & $E$ & $1/\sqrt n$ \\
        \midrule
        Swin-T            & trained      & 0.800 & 0.427 & 0.276 & 0.40 & 0\% & 0 & 0.408 \\
        Swin-T, no corners& trained      & 0.668 & 0.319 & 0.209 & 0.12 & 0\% & 0 & 0.408 \\
        Swin-T            & $g{=}1$      & 0.417 & 0.020 & 0.008 & $-0.14$ & 33\% & 0.012 & 0.408 \\
        Swin-T            & $g^\ast{=}1.8$ & 0.418 & 0.016 & 0.009 & $-0.14$ & 37\% & 0.012 & 0.408 \\
        \midrule
        ResNet-50         & trained      & 0.371 & $-0.110$ & $-0.080$ & $-0.38$ & 100\% & 0.187 & 0.447 \\
        ResNet-50         & $g{=}1$      & 0.428 & $-0.036$ & $-0.020$ & $-0.18$ & 75\% & 0.077 & 0.447 \\
        ResNet-50         & $g^\ast{=}1.15$ & 0.430 & $-0.038$ & $-0.021$ & $-0.21$ & 75\% & 0.088 & 0.447 \\
        \midrule
        ResNet-101        & trained      & 0.158 & 0.009 & $-0.022$ & $-0.96$ & 89\% & 0.244 & 0.213 \\
        ResNet-101        & $g{=}1$      & 0.229 & $-0.032$ & 0.004 & $-0.30$ & 50\% & 0.070 & 0.213 \\
        ResNet-101        & $g^\ast{=}0.95$ & 0.221 & $-0.029$ & 0.002 & $-0.32$ & 60\% & 0.069 & 0.213 \\
        \bottomrule
    \end{tabular}%
    }
\end{table}

Swin-T stage~3 is a coherent transport: straightness $0.80$, consecutive cosine $0.43$
and positive survival for every image and block.
Without the corner tokens it is still well above its random baseline ($0.67$ against
$0.42$), so the coherence is not only the growth of the corner tokens along their own
direction.
Its random baseline sits at $1/\sqrt 6$, as for ConvNeXt.

Both ResNets go the other way and are the only architectures here with genuine
reversal: opposed fraction $E$ is $0.19$ (ResNet-50) and $0.24$ (ResNet-101), against
about $0.07$--$0.09$ for their random baselines, while ConvNeXt and Swin have $E{=}0$.
Trained ResNet-50 is \emph{less} straight than its random baseline ($0.37$ against
$0.43$), with negative consecutive cosine ($-0.11$) and negative survival for every
image and block; ResNet-101 behaves similarly ($0.16$ against $0.22$ to $0.23$).
Random ResNet stages already show negative survival, unlike random ConvNeXt stages.
One candidate is the ReLU after the sum, which makes $f_i$ include a rectification of
$x+F_i(x)$ that can remove part of $x$; we have not tested it, and we report the ResNet
statistics as a fact about these checkpoints rather than as a mechanism.
Script: \texttt{scripts/transport\_coherence\_arch.py}.

\end{document}